\documentclass{article}
\usepackage{style/foci}
\usepackage{tgpagella}   %
\usepackage{tgheros}     %

\usepackage[utf8]{inputenc}
\usepackage[T1]{fontenc}
\usepackage{microtype}

\usepackage{amsmath}
\usepackage{amssymb}
\usepackage{amsfonts}
\usepackage{amsthm}
\usepackage{mathtools}
\usepackage{mathrsfs}
\usepackage{physics}
\usepackage{braket}
\usepackage{slashed}
\usepackage{nicefrac}
\usepackage{textcomp}
\usepackage{dsfont}
\usepackage{bbm}
\usepackage{bm}

\usepackage{graphicx}
\usepackage{subcaption}
\usepackage[export]{adjustbox}
\usepackage{float}
\usepackage{booktabs}
\usepackage{dcolumn}
\newcolumntype{d}[1]{D{.}{.}{#1}}
\usepackage{bigstrut, tabularx, multirow, makecell, diagbox}
\usepackage{colortbl}
\usepackage{tabularray}
\UseTblrLibrary{booktabs}
\usepackage{threeparttable}
\usepackage{tablefootnote}
\usepackage{fontawesome5}

\usepackage{placeins}
\usepackage{caption}
\usepackage{footnote}
\usepackage{enumitem}
\usepackage{multicol}
\usepackage{xspace}
\usepackage{titletoc}
\usepackage{titlesec}
\usepackage[bottom]{footmisc}
\usepackage{setspace}

\usepackage{wrapfig}
\usepackage{tikz}
\usepackage{quantikz}
\usepackage{dashbox}
\usepackage{mdframed}
\usepackage{marvosym}
\usepackage{pifont}
\usepackage{CJK}
\usepackage{url}

\usepackage[table,x11names]{xcolor}
\usepackage[most]{tcolorbox}
\tcbuselibrary{breakable}
\usetikzlibrary{decorations.pathreplacing, fit}

\definecolor{primaryblue}{HTML}{0066CC}
\definecolor{accentcyan}{HTML}{00D4AA}
\definecolor{warmorange}{HTML}{FF6B35}
\definecolor{deepgray}{HTML}{2C3E50}
\definecolor{lightgray}{HTML}{F8F9FA}
\definecolor{gradientstart}{HTML}{667eea}
\definecolor{gradientend}{HTML}{764ba2}

\definecolor{citecolor}{HTML}{0071bc}
\definecolor{citeblue}{RGB}{0, 113, 188}
\definecolor{linkcolor}{HTML}{9A4D92}
\definecolor{firebrick}{rgb}{0.698,0.133,0.133}

\definecolor{paleviolet}{HTML}{E1EEFC}
\definecolor{CarolinaUltraLight}{HTML}{E7F4FC}
\definecolor{lightgrey}{RGB}{247, 247, 247}
\definecolor{shadecolor}{HTML}{EFEFEF}
\definecolor{lightyellow}{rgb}{1.0, 0.95, 0.7}
\definecolor{lightblue}{rgb}{0.90, 0.95, 1.0}
\definecolor{light-gray}{gray}{0.95}

\definecolor{darkgrey}{rgb}{0.5, 0.5, 0.5}
\definecolor{darkgreen}{rgb}{0, 0.5, 0}
\definecolor{mydarkblue}{rgb}{0,0.08,0.45}
\definecolor{mydarkblue2}{rgb}{0.133, 0.133, 0.698}
\definecolor{echodrk}{HTML}{0099cc}
\definecolor{mymauve}{rgb}{0.58,0,0.82}
\definecolor{midnightblue}{rgb}{0.1,0.1,0.44}
\definecolor{oxfordblue}{rgb}{0.0,0.13,0.28}
\definecolor{prussianblue}{rgb}{0.0,0.19,0.33}
\definecolor{coolteal}{rgb}{0, 0.45, 0.45}
\definecolor{olive}{rgb}{0.1, 0.3, 0}
\definecolor{mypurple}{rgb}{0.5,0,0.5}
\definecolor{almond}{rgb}{0.94, 0.87, 0.8}

\definecolor{blue_ampEncoding}{HTML}{DAE8FC}
\definecolor{green_encoder}{HTML}{D5E8D4}
\definecolor{purple_decoder}{HTML}{E1D5E7}
\definecolor{yellow_measure}{HTML}{FFF2CC}
\definecolor{gray_block}{HTML}{F5F5F5}
\definecolor{pink_dru}{HTML}{FAD9D5}
\definecolor{orange_v}{HTML}{FAD7AC}

\definecolor{colorA}{rgb}{1,0,0}
\definecolor{colorB}{rgb}{0,0.3,1}
\definecolor{colorC}{rgb}{0.9,0.8,0.2}
\definecolor{colorD}{rgb}{0,0.65,0}
\definecolor{lesslightgray}{rgb}{0.5,0.5,0.5}
\definecolor{fundamental}{RGB}{55, 110, 111}
\definecolor{Gred}{RGB}{219, 50, 54}
\definecolor{ToCgreen}{RGB}{0, 128, 0}
\definecolor{Sepia}{RGB}{112, 66, 20}
\definecolor{Dblue}{rgb}{0,0.08,0.45}
\definecolor{Blue}{rgb}{0, 0, 0.8}
\definecolor{blue}{rgb}{0,0,1}
\definecolor{UNCblue!10}{rgb}{0.84,0.91,0.98}
\definecolor{RowAlt}{rgb}{0.98,0.98,0.99}

\definecolor{CarolinaBlue}{HTML}{7BAFD4}        %
\definecolor{CarolinaLightBlue}{HTML}{B3D4E5}   %
\definecolor{CarolinaUltraLight}{HTML}{E8F4F8}  %
\definecolor{CarolinaText}{HTML}{1C2B33}        %

\usepackage[pagebackref=true,breaklinks=true,colorlinks,hyperfootnotes=false]{hyperref}
\hypersetup{
  colorlinks,
  citecolor=citeblue,
  linkcolor=firebrick,
  urlcolor=firebrick
}
\usepackage[nameinlink,capitalize,noabbrev]{cleveref}

\titlespacing\section{0pt}{4pt plus 4pt minus 2pt}{-2pt plus 2pt minus 2pt}
\titlespacing\subsection{0pt}{2pt plus 4pt minus 2pt}{-2pt plus 2pt minus 2pt}
\titlespacing\subsubsection{0pt}{2pt plus 4pt minus 2pt}{-2pt plus 2pt minus 2pt}

\makeatletter
\def\th@remark{%
  \thm@headfont{\bfseries}%
  \normalfont %
  \thm@preskip\topsep \divide\thm@preskip\tw@
  \thm@postskip\thm@preskip
}
\makeatother

\theoremstyle{definition}

\tcbset{focithm/.style={
  enhanced, breakable, frame hidden,
  colback=black!5,
  width=\linewidth,
  enlarge left by=0pt, enlarge right by=0pt,
  boxsep=6pt, boxrule=0pt,
  left=4pt, right=4pt, top=1pt, bottom=1pt,
  arc=8pt,
  before skip=\topsep, after skip=\topsep
}}

\tcolorboxenvironment{theorem}{focithm}

\tcolorboxenvironment{lemma}{focithm}

\tcolorboxenvironment{corollary}{focithm}

\newtheorem{proposition}{Proposition}[section]
\tcolorboxenvironment{proposition}{focithm}

\tcolorboxenvironment{definition}{focithm}

\tcolorboxenvironment{assumption}{focithm}

\tcolorboxenvironment{claim}{focithm}

\tcolorboxenvironment{problem}{focithm}

\tcolorboxenvironment{question}{focithm}

\newtcolorbox{titleblock}{
  enhanced,
  frame hidden,
  colback=CarolinaUltraLight,
  colframe=CarolinaUltraLight,
  boxrule=0pt,
  arc=10pt,
  left=14pt,
  right=14pt,
  top=14pt,
  bottom=14pt,
  width=\linewidth,
  before skip=12pt plus 4pt,
  after skip=12pt plus 4pt,
  grow to left by=1.5pt,
  grow to right by=1.5pt,
  before upper={
    \setlength{\parindent}{0cm}
    \setlength{\parskip}{0.5cm}
  }
}

\crefname{theorem}{Theorem}{Theorems}
\crefname{proposition}{Proposition}{Propositions}
\crefname{lemma}{Lemma}{Lemmas}
\crefname{corollary}{Corollary}{Corollaries}
\crefname{definition}{Definition}{Definitions}
\crefname{assumption}{Assumption}{Assumptions}
\crefname{remark}{Remark}{Remarks}
\crefname{problem}{Problem}{Problems}
\crefname{property}{Property}{property}
\crefname{question}{Question}{Questions}

\numberwithin{equation}{section}
\numberwithin{theorem}{section}
\numberwithin{proposition}{section}
\numberwithin{definition}{section}
\numberwithin{lemma}{section}
\numberwithin{assumption}{section}
\numberwithin{remark}{section}

\newcommand{\best}[1]{\mathbf{#1}}

\def\1{\bm{1}}

\makeatletter
\let\save@mathaccent\mathaccent
\newcommand*\if@single[3]{%
    \setbox0\hbox{${\mathaccent"0362{#1}}^H$}%
    \setbox2\hbox{${\mathaccent"0362{\kern0pt#1}}^H$}%
    \ifdim\ht0=\ht2 #3\else #2\fi
}
\newcommand*\rel@kern[1]{\kern#1\dimexpr\macc@kerna}
\newcommand*\widebar[1]{\@ifnextchar^{{\wide@bar{#1}{0}}}{\wide@bar{#1}{1}}}
\newcommand*\wide@bar[2]{\if@single{#1}{\wide@bar@{#1}{#2}{1}}{\wide@bar@{#1}{#2}{2}}}
\newcommand*\wide@bar@[3]{%
    \begingroup
    \def\mathaccent##1##2{%
        \let\mathaccent\save@mathaccent
        \if#32 \let\macc@nucleus\first@char \fi
        \setbox\z@\hbox{$\macc@style{\macc@nucleus}_{}$}%
        \setbox\tw@\hbox{$\macc@style{\macc@nucleus}{}_{}$}%
        \dimen@\wd\tw@
        \advance\dimen@-\wd\z@
        \divide\dimen@ 3
        \@tempdima\wd\tw@
        \advance\@tempdima-\scriptspace
        \divide\@tempdima 10
        \advance\dimen@-\@tempdima
        \ifdim\dimen@>\z@ \dimen@0pt\fi
        \rel@kern{0.6}\kern-\dimen@
        \if#31
        \overline{\rel@kern{-0.6}\kern\dimen@\macc@nucleus\rel@kern{0.4}\kern\dimen@}%
        \advance\dimen@0.4\dimexpr\macc@kerna
        \let\final@kern#2%
        \ifdim\dimen@<\z@ \let\final@kern1\fi
        \if\final@kern1 \kern-\dimen@\fi
        \else
        \overline{\rel@kern{-0.6}\kern\dimen@#1}%
        \fi
    }%
    \macc@depth\@ne
    \let\math@bgroup\@empty \let\math@egroup\macc@set@skewchar
    \mathsurround\z@ \frozen@everymath{\mathgroup\macc@group\relax}%
    \macc@set@skewchar\relax
    \let\mathaccentV\macc@nested@a
    \if#31
    \macc@nested@a\relax111{#1}%
    \else
    \def\gobble@till@marker##1\endmarker{}%
    \futurelet\first@char\gobble@till@marker#1\endmarker
    \ifcat\noexpand\first@char A\else
    \def\first@char{}%
    \fi
    \macc@nested@a\relax111{\first@char}%
    \fi
    \endgroup
    }
\makeatother

\DeclareMathAlphabet{\mathsfit}{\encodingdefault}{\sfdefault}{m}{sl}
\SetMathAlphabet{\mathsfit}{bold}{\encodingdefault}{\sfdefault}{bx}{n}

\input{style/foci-covers}

\graphicspath{{figs/}}
\providecommand{\core}{LEAD-CXR\xspace}

\providecommand{\dci}[3]{$#1$\,{\scriptsize[$#2$,\,$#3$]}}
\providecommand{\vci}[3]{$#1$\,{\scriptsize[$#2$,\,$#3$]}}
\definecolor{wingreen}{RGB}{0,135,62}
\definecolor{lossred}{RGB}{204,32,39}
\providecommand{\dd}[3]{\ifdim#2pt>0pt\textcolor{wingreen}{$#1$\,$\uparrow$}\else\ifdim#3pt<0pt\textcolor{lossred}{$#1$\,$\downarrow$}\else\textcolor{gray}{$#1$}\fi\fi}

\renewcommand{\best}[1]{\textbf{#1}}
\providecommand{\second}[1]{\underline{#1}}
\providecommand{\gain}[1]{\,{\scriptsize(\textcolor{green!50!black}{\ensuremath{\uparrow}\,#1})}}
\providecommand{\gainns}[1]{\,{\scriptsize(\textcolor{gray}{\ensuremath{\uparrow}\,#1})}}
\usepackage{pifont}
\definecolor{leadblue}{HTML}{2B5CAB}
\colorlet{leadfill}{leadblue!10}
\providecommand{\oursrow}{\rowcolor{leadfill}}

\makeatletter
\renewcommand{\focifootnotes}{%
  \foci@blfootnote{\textsuperscript{\Letter}Corresponding author: \texttt{\foci@email}}}
\renewcommand{\foci@contactline}{%
  {\footnotesize\color{black!65}\textbf{Email:}~\texttt{\foci@email}\par}}
\makeatother

\begin{document}

\fociauthor{Yu-Chao Huang}{2}
\fociauthor{Nicholas Konz}{2}
\fociauthor{Tianlong Chen}{1,2,\focicorr}

\fociaffil{\textsuperscript{1}Foci Labs (fo.ci)\quad
\textsuperscript{2}University of North Carolina at Chapel Hill}
\fociemail{tianlong@cs.unc.edu}

\pagestyle{fancy}
\fancyhf{}
\renewcommand{\headrulewidth}{0.4pt}
\chead{\small\scshape LEAD-CXR: Distilling Longitudinal ECGs into Chest X-Ray Models
\unskip}
\cfoot{\small\thepage}

\focicover
\focifootnotes

\section{Introduction}
\label{sec:intro}

\begin{wrapfigure}{r}{0.5\linewidth}
\vspace{-1.2em}
\centering
\includegraphics[width=\linewidth]{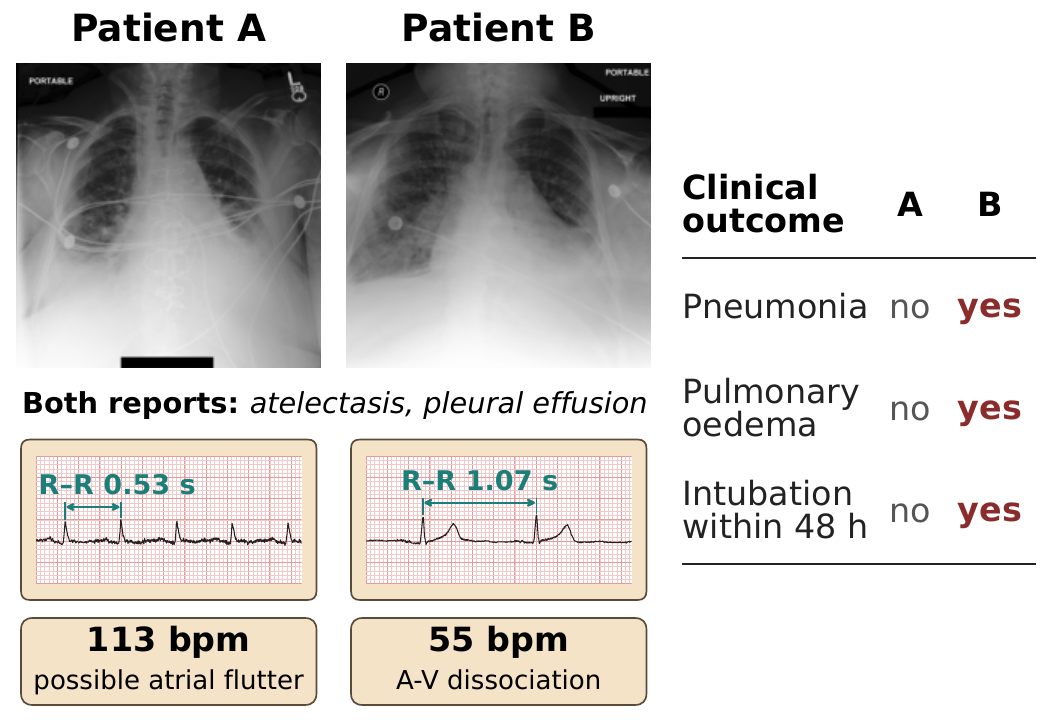}
\caption{Patients can have similar reports, age, and sex, yet very different ECGs and clinical outcomes, highlighting the limits of image-report supervision for learning cardiac physiology.}
\label{fig:problem}
\vspace{-1em}
\end{wrapfigure}

\begin{figure*}[t]
\centering
\includegraphics[width=\textwidth]{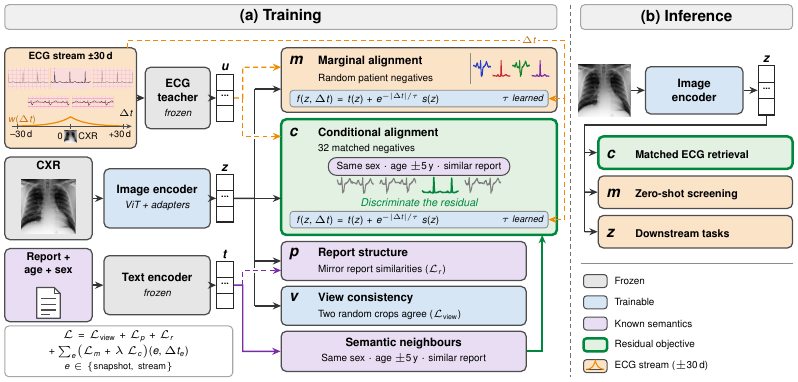}
\vspace{-1.0em}
\caption{\textbf{\core overview.}
\textbf{(a)}~A frozen ECG teacher supervises each CXR using repeated recordings within $30$ days before or after imaging.
Marginal alignment retains shared image-ECG information, while conditional alignment contrasts patients matched on report, age, and sex.
Time-conditioned heads combine time-invariant and exponentially decaying components at each image-to-ECG offset $\Delta t$.
\textbf{(b)}~Inference takes only a CXR as input: no ECG, report, or demographics are needed, and the temporal heads are folded at $\Delta t=0$.}
\label{fig:teaser}
\end{figure*}

Large-scale image-report pretraining has advanced chest X-ray (CXR) representation learning by using radiology reports as readily available supervision~\cite{huang2021gloria,boecking2022making,zhang2022convirt,zhou2022refers,tiu2022chexzero,wang2022medclip}.
Reports describe selected findings from a static anatomical image, but provide limited supervision for cardiac physiology (\cref{fig:problem}).
Recognizing these findings does not directly supervise a model to capture the heart's electrical activity or its variation over time.
This motivates incorporating physiological measurements as an additional training modality to improve clinically relevant prediction from CXRs.

Electrocardiogram (ECG) waveforms measure cardiac electrical activity over successive beats, capturing heart rate, rhythm, and conduction patterns~\cite{hannun2019cardiologist,ribeiro2020automatic,attia2019screening,attia2019af,siontis2021ai}.
Patients may also have repeated ECGs acquired at irregular intervals around an imaging study, providing longitudinal observations of their physiology.
Together, these recordings offer complementary supervision to the image and its report.
Prior work shows that CXR models can predict cardiac structural abnormalities and function~\cite{bhave2024deep,ueda2023artificial}, motivating the use of measured physiology to supervise clinically informative visual features.
We study how longitudinal ECG supervision can improve pretrained CXR representations while requiring only an image at inference.

Prior work incorporates physiological supervision into CXR representation learning.
PaCX-MAE~\cite{liu2026pacx} aligns image representations with paired ECG features, demonstrating the potential of ECG supervision.
However, learning from paired ECGs leaves two challenges unresolved.

\noindent\textbf{\ding{182} Learning beyond report-shared information.}
Marginal image-ECG alignment can improve by capturing findings already described in the report, such as cardiomegaly or a pacemaker.
Its objective does not explicitly distinguish this shared information from physiological differences among patients with similar reports.
ECG supervision therefore provides an opportunity to learn beyond reported findings, but marginal alignment alone does not specifically target that opportunity.

\noindent\textbf{\ding{183} Learning from irregular longitudinal recordings.}
Each CXR is a single high-dimensional anatomical snapshot, while a patient may have several ECGs recorded over the surrounding hours or weeks.
These recordings provide repeated physiological observations, sharing persistent traits while varying with the patient's state.
Using only one nearby ECG leaves additional supervision unused, while treating all recordings as interchangeable ignores their temporal separation from the image.

We propose \core (\underline{L}ongitudinal \underline{E}CG \underline{A}lignment and \underline{D}istillation for \underline{C}hest \underline{X}-\underline{r}ays), which addresses these challenges through conditional and time-conditioned ECG distillation
(\cref{fig:teaser,sec:method}).
Alongside marginal alignment, conditional alignment contrasts patients matched on report, age, and sex to target physiological differences beyond these variables.
Time-conditioned prediction heads account for irregular image-to-ECG offsets, allowing longitudinal recordings to supervise the same image.

Under exact conditional sampling, features explained entirely by these variables cannot reduce the expected conditional loss below its chance-level value (\cref{prop:cond}).
Report neighborhoods approximate this sampling rule in practice.
Both heads update the same image representation, allowing shared information and additional physiological associations to contribute to learning.

To learn from irregular recordings, \core queries each image-side ECG prediction head at the corresponding temporal offset $\Delta t$.
Each head combines a time-invariant component with an exponentially decaying component, allowing its prediction to depend on the interval between imaging and ECG acquisition.
This structure lets repeated physiological observations supervise the same image while accounting for their temporal offsets.
At inference, the heads fold into fixed heads at $\Delta t=0$.
Downstream prediction uses the image representation directly, requiring only a CXR.

We evaluate clinical transfer on two strong CXR vision transformer encoders, RAD-DINO and CXR-MAE~\cite{perez2025exploring,xiao2023delving}.
\core yields higher mean performance than the same frozen backbones across all eight downstream task groups, with paired $95\%$ confidence intervals above zero in $14$ of $16$ task and backbone combinations (\cref{sec:exp-down}).
Gains reach $5.6$ AUROC points for radiographic finding classification.
On CheXchoNet, \core improves detection of echo-confirmed severe left ventricular hypertrophy or left ventricular dilation by a mean $3.0$ AUROC points across both encoders using only $1\%$ of training patients.
These results demonstrate benefits for clinically relevant prediction when labeled data are scarce.

We also evaluate physiological information after accounting for reports and demographics.
Temporal analyses indicate improved prediction of physiological traits shared across repeated ECG recordings (\cref{sec:exp-stream}).
Occlusion and attribution analyses further support greater reliance on the cardiac region for ECG identification relative to frozen encoders.
Together, these analyses connect the learned representations to persistent physiological patterns and cardiac image regions.

\paragraph{Contributions.}
We make three contributions:
\begin{itemize}
    \item \textbf{Learning from longitudinal physiological supervision.}
    We introduce \core, combining marginal and conditional ECG distillation with time-conditioned prediction heads to learn from irregular recordings while retaining CXR-only inference.

    \item \textbf{Clinical transfer with limited labels.}
    We demonstrate improved prediction across eight downstream task groups and label-efficient detection of echo-confirmed left ventricular abnormalities on CheXchoNet.

    \item \textbf{Evaluating the physiological information learned.}
    We establish an ECG-based evaluation that accounts for reports and demographics, and use temporal and spatial analyses to examine the physiological associations and image regions captured by the learned representations.
\end{itemize}

\section{Related Work}
\label{sec:related}

\paragraph{CXR representation learning.}
Early CXR classifiers learn from labels mined from reports~\cite{wang2017chestxray8,irvin2019chexpert,rajpurkar2017chexnet}, while image-report learning uses naturally paired clinical data to reduce annotation requirements~\cite{zhang2022convirt,zhou2022refers,tiu2022chexzero,xu2023elixr}, and variants use unpaired or article-derived data~\cite{wang2022medclip,zhang2025multimodal}.
GLoRIA aligns global and local image-text features~\cite{huang2021gloria}.
BioViL improves domain-specific text representations~\cite{boecking2022making}, and MGCA models correspondences at several semantic levels~\cite{wang2022mgca}.
MedKLIP and KAD incorporate structured medical knowledge~\cite{wu2023medklip,zhang2023kad}, MRM jointly reconstructs masked image patches and report tokens~\cite{zhou2023mrm}, and CARZero improves cross-modal alignment for zero-shot classification~\cite{lai2024carzero}.
Image-only self-supervision~\cite{chen2020simclr,he2020moco,grill2020byol,caron2021dino} offers a complementary route: CXR-MAE uses masked reconstruction~\cite{xiao2023delving}, RAD-DINO learns transferable features without reports~\cite{perez2025exploring}, and CheXWorld models anatomical structure and domain variation~\cite{yue2025chexworld}.
CXR models also predict cardiac function, biological age, and long-term mortality~\cite{ueda2023artificial,raghu2021age,lu2019mortality}; we add physiological supervision to strong pretrained encoders.

\paragraph{Cross-modal physiological supervision.}
Cross-modal distillation transfers supervision from a teacher modality into a paired student modality~\cite{gupta2016cross,aytar2016soundnet}, extending knowledge distillation~\cite{hinton2015distilling,romero2015fitnets,tian2020crd}.
For CXR learning, X-WIN transfers volumetric CT knowledge through prediction of latent projections~\cite{yang2026xwin}.
Self-supervised ECG encoders and foundation models provide learned targets for cardiac physiology~\cite{ecgfounder,ecgfm,hubertecg,merl,stmem,ecgjepa,kiyasseh2021clocs}.
Symile studies higher-order multimodal information, including CXRs, ECGs, and laboratory measurements~\cite{saporta2024symile}.
PaCX-MAE applies physiological distillation to CXR learning~\cite{liu2026pacx}.
We instead learn from repeated ECGs and target differences among patients with similar reports, age, and sex.

\paragraph{Conditional and longitudinal learning.}
Conditional contrastive learning changes which variables positive or negative pairs share~\cite{tsai2022conditional}, while supervised, hard-negative, and debiased contrastive learning redefine positives or correct negative sampling~\cite{khosla2020supcon,robinson2021hard,chuang2020debiased}.
CXR models readily encode demographics and site-specific shortcuts~\cite{gichoya2022race,zech2018variable,degrave2021shortcuts}, a form of shortcut learning~\cite{geirhos2020shortcut}, so we use report and demographic neighborhoods to approximate conditional negatives.
Irregular clinical time series use decay, time-aware, and continuous-time models~\cite{che2018grud,baytas2017tlstm,rubanova2019latent,shukla2021mtan}.
BioViL-T uses prior images and reports for temporal vision-language learning~\cite{bannur2023temporal}.
DDL-CXR addresses asynchronous EHR and imaging data through latent image generation for multimodal prediction~\cite{yao2024asynchronicity}, and other work fuses imaging with EHR data~\cite{hayat2022medfuse,huang2020fusion}.
\core instead uses irregular ECGs, modeled by their offset to the image, to supervise a single CXR.

\section{\core: Learning from Longitudinal ECGs}
\label{sec:method}
\paragraph{Notations.}
Lowercase letters denote vectors and uppercase letters the corresponding random variables, so $Z$, $U$, and $S$ are the image representation, ECG teacher feature, and known semantics.
For vectors $a,b$, we write $\langle a,b\rangle:=a^\top b$ and $\cos(a,b):=\langle a,b\rangle/(\|a\|_2\|b\|_2)$.
$I(Z;U\mid S)$ denotes conditional mutual information, and $p(u\mid s)$ the distribution of $U$ given $S=s$.
We report estimates as $a\,[b,c]$, where $[b,c]$ is the paired $95\%$ patient-cluster bootstrap interval.

\subsection{Marginal and Conditional Alignment}
\label{sec:method-setup}
\label{sec:method-alignment}

Each CXR $x_i$ has a report $r_i$, demographics $d_i$ comprising age and sex, and ECG recordings
$\mathcal{E}_i=\{(e_{ij},\Delta t_{ij}):|\Delta t_{ij}|\leq30\,\mathrm{d}\}$.
The offset $\Delta t_{ij}$ is ECG acquisition time minus image acquisition time; $s_i=(r_i,d_i)$ denotes the matching context.
We adapt a pretrained CXR vision transformer through adapters~\cite{houlsby2019adapters} with [CLS] representation $z_i=F_\theta(x_i)$.
A frozen ECGFounder teacher~\cite{ecgfounder} supplies features $u_{ij}=T_{\mathrm{ECG}}(e_{ij})$.
Frozen CXR-BERT report embeddings~\cite{boecking2022making} provide patient matching and report similarity supervision.

\paragraph{Marginal alignment.}
We align image and ECG features through cross-modal distillation~\cite{gupta2016cross} with random-patient negatives.
For a selected ECG feature $u_i$ at offset $\Delta t_i$,
\begin{equation}
\begin{aligned}
\mathcal{L}_{m}
={}&
\frac{1}{2}\,
\mathrm{InfoNCE}_{\leftrightarrow}
\big(m(z_i,\Delta t_i),k_m(u_i);\tau_m\big)
+\frac{1}{B}\sum_{i=1}^{B}
\left[1-\cos\big(h(z_i,\Delta t_i),u_i\big)\right].
\end{aligned}
\label{eq:marginal}
\end{equation}
Here $B$ counts anchors with ECG supervision, $m$ is the marginal image head, $k_m$ is a trainable ECG projection, and $h$ predicts teacher features directly.
$\mathrm{InfoNCE}_{\leftrightarrow}$ sums both alignment directions~\cite{cpc}; the factor $1/2$ averages them.
Same-patient negatives are masked.
Contrastive features are $\ell_2$-normalized, with learned temperature $\tau_m$.
The marginal objective retains shared image-ECG information, including information explained by reported findings.

\paragraph{Conditional alignment.}
Conditional alignment uses negatives matched on known semantics (report, age, sex).
We sample $K$ neighbors $\mathcal{N}_K(i)$ from different patients matched by report similarity, age, and sex, and minimize
\begin{equation}
\mathcal{L}_{c}
=-\frac{1}{B}\sum_{i=1}^{B}\log
\frac{\exp(\ell_{ii})}
{\exp(\ell_{ii})+\sum_{j\in\mathcal{N}_K(i)}\exp(\ell_{ij})},
\label{eq:conditional}
\end{equation}
where $\ell_{ij}=\langle c(z_i,\Delta t_i),k_c(u_j)\rangle/\tau_c$.
The conditional image head $c$ and ECG projection $k_c$ produce normalized features, with learned temperature $\tau_c$.
Conditional contrastive learning motivates this construction~\cite{tsai2022conditional}.

\begin{proposition}
\label{prop:cond}
Let $\mathcal{L}^{\mathrm{ideal}}_c$ denote conditional InfoNCE on $(Z,U,S)$ with $K$ negatives drawn independently from $p(u\mid s)$.
Then
\[
I(Z;U\mid S)\geq\log(K+1)-\mathbb{E}[\mathcal{L}^{\mathrm{ideal}}_c].
\]
If $Z$ and $U$ are conditionally independent given $S$, then $\mathbb{E}[\mathcal{L}^{\mathrm{ideal}}_c]\geq\log(K+1)$.
\end{proposition}

Features determined entirely by the matching variables cannot reduce the ideal expected loss below chance (proof in the supplementary material).
The bound concerns exact conditional sampling; report neighborhoods and offset-matched stream negatives remain approximations.
Separate marginal and conditional heads retain shared image-ECG information and target differences among matched patients through the same representation $z_i$.

\subsection{Time-Conditioned Training and Inference}
\label{sec:method-stream}
\label{sec:method-training}

Time-conditioned heads turn irregular longitudinal ECGs into usable supervision.
Each image-side ECG head $k\in\{m,c,h\}$ has unnormalized output
\begin{equation}
g_k(z,\Delta t)
=a_k(z)+\exp\left(-\frac{|\Delta t|}{\rho_k}\right)b_k(z),
\label{eq:temporal-head}
\end{equation}
where $a_k$ is a time-invariant component, $b_k$ is an exponentially decaying component, and $\rho_k$ is a learned positive timescale.
Contrastive heads normalize the combined output.
These components parameterize temporal dependence and need not identify distinct biological traits and states.

Each update uses a seed-fixed snapshot ECG within $\pm24$ hours of imaging, when available, and one ECG sampled uniformly from the patient's $\pm30$-day stream.
Both supervise the shared $z_i$ at their respective offsets.
Conditional stream negatives retain report, age, and sex matching, with similar offsets where available.
The full objective is
\begin{equation}
\begin{aligned}
\mathcal{L}
={}&\mathcal{L}_{\mathrm{view}}+\mathcal{L}_{p}+\mathcal{L}_{r}
+\sum_{q\in\{\mathrm{snapshot},\mathrm{stream}\}}
\left(\mathcal{L}_{m}^{q}+\lambda\mathcal{L}_{c}^{q}\right),
\qquad\lambda=1.
\end{aligned}
\label{eq:full-objective}
\end{equation}
Each ECG loss averages over eligible anchors; images without ECGs contribute only to image and report terms.
The report loss $\mathcal{L}_r$ matches image-side and report similarity distributions using KL divergence.
The view loss $\mathcal{L}_{\mathrm{view}}$ aligns two image views; the preservation loss $\mathcal{L}_p$ constrains changes from the pretrained encoder through global-feature and patch-relation matching.
Adapter configuration, sampling rules, hyperparameters, and parameter counts are given in the supplementary material.

At inference, downstream tasks use $z=F_\theta(x)$ and discard the training heads.
For ECG readouts, $g_k(z,0)=a_k(z)+b_k(z)$ folds into a fixed head with the snapshot head's shape.
Encoding a CXR requires no ECG, report, demographic input, or temporal offset.

\section{Experiments}
\label{sec:exp}

We first test clinical transfer against frozen features and in-batch ECG distillation (\cref{sec:exp-down}), then examine physiology beyond reports across encoders (\cref{sec:exp-main}).
Ablations assess conditional alignment and longitudinal supervision (\cref{sec:exp-ablation,sec:exp-stream}).
Finally, we test external images far from MIMIC-CXR and examine cardiac-region evidence (\cref{sec:exp-shift,sec:exp-why}).

\paragraph{Data and models.}
\label{sec:exp-setup}
We pair MIMIC-CXR-JPG with MIMIC-IV-ECG~\cite{johnson2019mimic,johnson2019jpg,gow2023mimicecg}, both distributed by PhysioNet~\cite{goldberger2000physiobank}, and take EHR labels from MIMIC-IV~\cite{johnson2023mimiciv}.
External tests use NIH-14, VinDr-CXR, Shenzhen TB, and CheXchoNet~\cite{wang2017chestxray8,rajpurkar2017chexnet,nguyen2022vindr,jaeger2014two,bhave2024deep}.
Excluding development patients leaves $107{,}035$ images with ECGs within $24$ hours and $168{,}790$ within $30$ days.
RAD-DINO and CXR-MAE~\cite{perez2025exploring,xiao2023delving} use frozen ECGFounder and CXR-BERT teachers.
We compare frozen, marginal-only, and \core features; adapted arms share adapters and training schedules.

\paragraph{Protocols and uncertainty.}
MIMIC probes use official validation; laboratory and event probes include fixed reports and demographics.
Physiology analyses use development patients.
Adapted scores average seeds; paired $95\%$ patient-cluster intervals use $2{,}000$ shared bootstrap draws~\cite{efron1979bootstrap}, and pooled contrasts average same-seed differences.
Scores are $\times100$; the official test is unevaluated.

\subsection{Clinical Transfer and Label Efficiency}
\label{sec:exp-down}

\core improves mean performance over the same frozen backbone across all eight task groups on RAD-DINO and CXR-MAE (\cref{tab:down}).
Averaged over the seven AUROC groups and both backbones, the gain is $1.7$ points, reaching $5.6$ on CXR-MAE; paired intervals are above zero in $14$ of $16$ comparisons.
Both EHR cardiac-label intervals cross zero; per-task results are in the supplementary material.
AUROC measures classification and $R^2$ measures continuous laboratory prediction.
EHR and event groups both include one-year mortality under different eligibility rules, defined in the supplementary material.

\begin{table}[t]
\centering
\caption{\textbf{Clinical transfer from frozen features.}
Task-specific probes compare frozen and \core features using AUROC, or $R^2$ for laboratory values, all $\times100$.
Bold marks larger estimates; arrows show mean differences, without indicating significance.}
\label{tab:down}
\footnotesize
\setlength{\tabcolsep}{1.2pt}
\begin{tabular}{@{}lc>{\columncolor{leadfill}}cc>{\columncolor{leadfill}}c@{}}
\toprule
& \multicolumn{2}{c}{CXR-MAE} & \multicolumn{2}{c}{RAD-DINO} \\
\cmidrule(lr){2-3}\cmidrule(l){4-5}
Task & Frozen & \core & Frozen & \core \\
\midrule
Radiographic findings (12) & 72.69 & \best{78.32}\gain{5.63} & 78.27 & \best{80.70}\gain{2.43} \\
Acute tasks (9) & 77.75 & \best{80.11}\gain{2.36} & 78.42 & \best{79.84}\gain{1.42} \\
EHR cardiac labels (8) & 78.03 & \best{80.19}\gain{2.16} & 81.56 & \best{81.67}\gain{0.11} \\
Abnormal lab flags (8) & 64.44 & \best{65.76}\gain{1.32} & 64.21 & \best{65.44}\gain{1.23} \\
Lab values (50) & 7.80 & \best{9.28}\gain{1.48} & 7.18 & \best{8.56}\gain{1.38} \\
One-year events (4) & 81.07 & \best{82.31}\gain{1.24} & 81.03 & \best{81.92}\gain{0.89} \\
Shenzhen TB & 95.43 & \best{96.50}\gain{1.07} & 96.31 & \best{97.34}\gain{1.03} \\
VinDr-CXR & 92.89 & \best{94.19}\gain{1.30} & 93.64 & \best{94.89}\gain{1.25} \\
\bottomrule
\end{tabular}
\end{table}

\begin{figure}[t]
\centering
\includegraphics[width=0.58\linewidth]{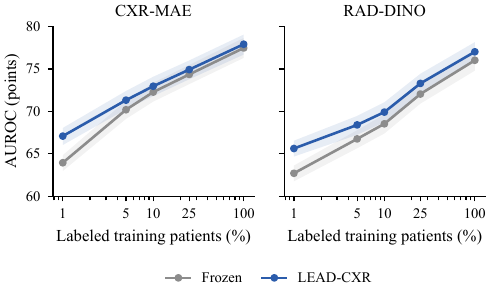}
\caption{\textbf{CheXchoNet label efficiency.}
AUROC for echo-confirmed severe left ventricular hypertrophy or dilation is plotted against the fraction of training patients.
Points show seed means; bands show absolute $95\%$ patient-cluster intervals.}
\label{fig:clinical-labels}
\end{figure}

\paragraph{Screening with few clinical labels.}
\core improves CheXchoNet AUROC at every evaluated label fraction on both backbones (\cref{fig:clinical-labels}).
The mean gain is $3.0$ points with $1\%$ of training patients, compared with $0.7$ when all are labeled.

\paragraph{Clinical transfer beyond in-batch ECG distillation.}
\core improves over marginal-only on radiographic, acute, laboratory, event, and external classification groups on both encoders, with paired intervals above zero (\cref{tab:clinical-components}).
Marginal-only uses an in-batch image-ECG contrastive objective adapted from PaCX-MAE~\cite{liu2026pacx} with the same encoder, adapters, data, and schedule.
The EHR cardiac comparison is inconclusive on RAD-DINO; $1\%$ CheXchoNet gains are supported on both encoders.
Under PaCX-MAE's published probe protocol, \core also has higher mean AUROC on every task and backbone; some CXR-MAE intervals include zero (full results in the supplementary material).

\begin{table}[t]
\centering
\caption{\textbf{Clinical component comparison.}
Linear probes compare frozen, marginal-only, and \core features using AUROC, or $R^2$ for laboratory values, all $\times100$.
Bold marks the largest estimate per backbone.}
\label{tab:clinical-components}
\footnotesize
\setlength{\tabcolsep}{2.2pt}
\begin{tabular}{@{}lcc>{\columncolor{leadfill}}ccc>{\columncolor{leadfill}}c@{}}
\toprule
& \multicolumn{3}{c}{CXR-MAE} & \multicolumn{3}{c}{RAD-DINO} \\
\cmidrule(lr){2-4}\cmidrule(l){5-7}
Task & Frozen & Marginal & \begin{tabular}[b]{@{}c@{}}LEAD-\\CXR\end{tabular} & Frozen & Marginal & \begin{tabular}[b]{@{}c@{}}LEAD-\\CXR\end{tabular} \\
\midrule
12 findings & 72.69 & 75.86 & \best{78.32} & 78.27 & 79.23 & \best{80.70} \\
9 acute tasks & 77.75 & 78.89 & \best{80.11} & 78.42 & 78.88 & \best{79.84} \\
8 EHR cardiac & 78.03 & 78.83 & \best{80.19} & 81.56 & \best{81.77} & 81.67 \\
8 lab flags & 64.44 & 65.41 & \best{65.76} & 64.21 & 64.85 & \best{65.44} \\
50 lab values & 7.80 & 8.89 & \best{9.28} & 7.18 & 7.92 & \best{8.56} \\
4 1-yr events & 81.07 & 81.97 & \best{82.31} & 81.03 & 81.54 & \best{81.92} \\
Shenzhen TB & 95.43 & 95.85 & \best{96.50} & 96.31 & 96.59 & \best{97.34} \\
VinDr-CXR & 92.89 & 93.13 & \best{94.19} & 93.64 & 94.01 & \best{94.89} \\
\midrule
CheXchoNet, $1\%$ & 63.94 & 66.27 & \best{67.08} & 62.70 & 64.97 & \best{65.62} \\
\bottomrule
\end{tabular}
\end{table}

\subsection{Physiological Information Beyond Reports}
\label{sec:exp-main}
\label{sec:exp-physiology}

\core captures additional physiology beyond reports and demographics across seven encoders, identifying the patient's ECG far above chance (\cref{tab:main}).
We measure added information as the held-out gain from adding image features to report embeddings, age, and sex: $\Delta R^2$ for eight continuous ECG measurements and $\Delta$AUROC for eleven binary statements.
Identification selects the patient's ECG among $16$ matched candidates (chance $6.25\%$), using an image-feature probe or a zero-shot ECG head.
Screening reports abnormal-ECG AUROC; \cref{tab:main} uses ECG heads for both tasks.
Neighbour agreement is mutual $10$-nearest-neighbour overlap between image and ECG-residual neighbourhoods.
Beyond heart size measures the share of added information retained after conditioning on nine heart-geometry measures (definitions in the supplementary material).

\begin{table}[t]
\centering
\caption{\textbf{Physiology beyond reports and demographics.}
Development scores ($\times100$) compare seven adapted encoders; parentheses show changes from frozen features for the final columns.
Green marks paired $95\%$ intervals above zero; grey marks intervals including zero.}
\label{tab:main}
\footnotesize
\setlength{\tabcolsep}{2pt}
\begin{tabular}{@{}lcccc@{}}
\toprule
Encoder & \begin{tabular}[b]{@{}c@{}}ECG\\identification\end{tabular} & \begin{tabular}[b]{@{}c@{}}ECG\\screening\end{tabular}
& \begin{tabular}[b]{@{}c@{}}Neighbour\\agreement\end{tabular} & \begin{tabular}[b]{@{}c@{}}Beyond\\heart size\end{tabular} \\
\midrule
\multicolumn{5}{@{}l}{\emph{CXR image-only}} \\
\hspace{0.3em}RAD-DINO~\cite{perez2025exploring} & 35.88 & 69.38 & 6.61\gain{1.54} & 83.7\gain{4.45} \\
\hspace{0.3em}CXR-MAE~\cite{xiao2023delving} & 34.47 & 69.05 & 5.87\gain{2.18} & 82.9\gain{3.58} \\
\multicolumn{5}{@{}l}{\emph{Image-text}} \\
\hspace{0.3em}XraySigLIP-B~\cite{chen2024vision} & 29.12 & 67.45 & 5.16\gain{0.99} & 80.2\gain{5.51} \\
\hspace{0.3em}BiomedCLIP~\cite{zhang2025multimodal} & 26.34 & 65.26 & 3.77\gain{1.83} & 74.7\gain{7.43} \\
\hspace{0.3em}CLIP-B/16~\cite{radford2021learning} & 28.33 & 67.16 & 4.69\gain{3.46} & 78.1\gain{15.79} \\
\multicolumn{5}{@{}l}{\emph{General image-only}} \\
\hspace{0.3em}DINOv2-B~\cite{oquab2023dinov2} & 29.83 & 67.55 & 5.45\gain{3.12} & 80.7\gain{11.17} \\
\hspace{0.3em}ImageNet MAE~\cite{he2022masked} & 26.17 & 66.24 & 4.07\gain{2.22} & 74.8\gainns{2.23} \\
\bottomrule
\end{tabular}
\end{table}

Added information rises from $3.14$ to $4.22$ on RAD-DINO and from $3.08$ to $4.21$ on CXR-MAE, with paired gains of \dci{+1.08}{0.81}{1.35} and \dci{+1.13}{0.81}{1.42}.
Intervals are above zero on $12$ of $19$ ECG targets for RAD-DINO and $11$ for CXR-MAE, and below zero on none (per-target results in the supplementary material).
Neighbour agreement improves on all seven encoders with intervals above zero.
Six retain a larger share of added information after conditioning on heart geometry; the ImageNet MAE interval includes zero.

\paragraph{Distinguishing patients with similar reports.}
Report-blind ranking improves from $60.3\%$ to $62.5\%$ on RAD-DINO and from $61.3\%$ to $63.0\%$ on CXR-MAE, while reports and demographics alone reach $52.1\%$.
The frozen survey finds no consistent added-information advantage from report supervision alone (full survey in the supplementary material).

\begin{figure}[t]
\centering
\includegraphics[width=0.58\linewidth]{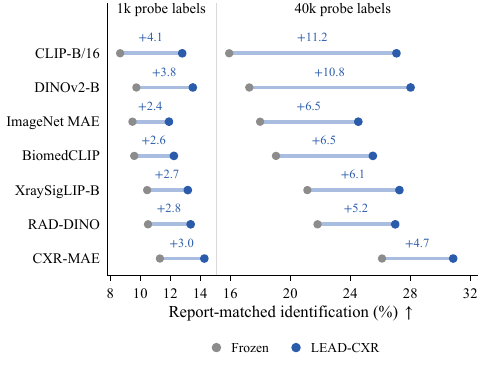}
\caption{\textbf{Transfer across pretrained encoders.}
Matched-identification probes compare frozen and \core features with $1$k labels (left) and $40$k (right).
Grey points show frozen scores, blue points show \core seed means, and annotations show gains in points.}
\label{fig:main-backbones}
\end{figure}

\paragraph{Transfer across encoders.}
\label{sec:exp-generalization}
Identification probes improve on every evaluated backbone at both label budgets, spanning general-domain, image-text, and CXR-specialized encoders (\cref{fig:main-backbones}).
Each adapted encoder is compared with its own frozen checkpoint under the same probe protocol.
The $15$-encoder frozen survey and $13$-encoder neighbourhood analysis cover different encoder sets, both reported in the supplementary material.

Identification and screening improve over marginal-only with every tested ECG teacher, and report-encoder swaps retain identification gains but affect finding classification (supplementary material).

\begin{figure*}[t]
\centering
\includegraphics[width=\textwidth]{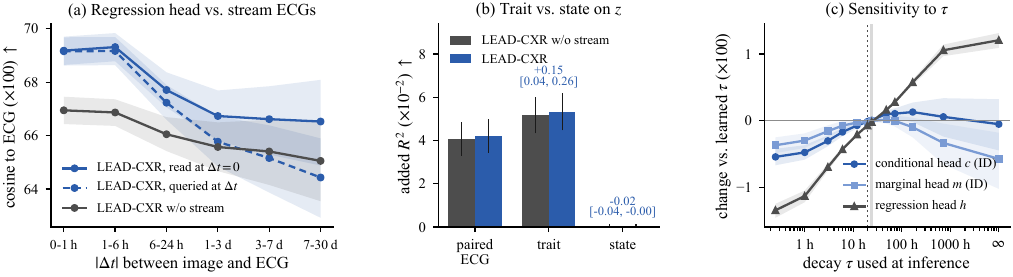}
\caption{\textbf{Temporal evidence from repeated ECGs.}
Panels compare readout agreement, added $R^2$ for paired, persistent, and residual targets, and decay sensitivity.
Grey marks learned decay, the dashed line the independently fitted value, and bands and bars show 95\% CIs.}
\label{fig:stream}
\end{figure*}

\subsection{Contribution of Conditional Alignment}
\label{sec:exp-ablation}

Conditional alignment supplies most of the identification increment, adding $4.6$ points on RAD-DINO and $4.3$ on CXR-MAE over marginal $+$ report (\cref{tab:ablation}).
We compare nested arms with shared adapters, schedule, data order, and snapshot pairing.
Marginal-only combines marginal ECG alignment, view consistency, and preservation losses; marginal $+$ report adds report distillation.
\core w/o stream adds conditional alignment, and \core adds longitudinal supervision with time-conditioned heads.
Identification uses zero-shot heads or a $40$k-label feature probe; screening evaluates all images and those without reported cardiac findings.
Retrieval measures image-to-ECG partial correlation (details in the supplementary material).

\begin{table}[t]
\centering
\caption{\textbf{Component contributions.}
Identification, screening, and retrieval compare nested training arms.
Scores are seed means ($\times100$); bold marks the largest estimate per backbone.}
\label{tab:ablation}
\footnotesize
\setlength{\tabcolsep}{2pt}
\begin{tabular}{@{}lccccc@{}}
\toprule
& \multicolumn{2}{c}{Identification} & \multicolumn{2}{c}{Screening} & \\
\cmidrule(lr){2-3}\cmidrule(lr){4-5}
Arm & Zero-shot & Probe & All & \begin{tabular}[b]{@{}c@{}}Report-\\negative\end{tabular} & Retrieval \\
\midrule
\multicolumn{6}{@{}l}{\emph{CXR-MAE}} \\
Marginal-only & 29.54 & 29.85 & 67.37 & 66.41 & 16.16 \\
Marginal $+$ report & 29.09 & 29.66 & 67.06 & 66.16 & 15.77 \\
\core w/o stream & 33.39 & 30.26 & 67.66 & 67.00 & 15.94 \\
\oursrow \core & \best{34.47} & \best{30.86} & \best{69.05} & \best{68.26} & \best{16.68} \\
\midrule
\multicolumn{6}{@{}l}{\emph{RAD-DINO}} \\
Marginal-only & 30.09 & 24.80 & 68.43 & 67.96 & 16.59 \\
Marginal $+$ report & 30.29 & 25.18 & 68.38 & 67.93 & 16.49 \\
\core w/o stream & 34.85 & 26.36 & 68.61 & 68.24 & 16.89 \\
\oursrow \core & \best{35.88} & \best{27.00} & \best{69.38} & \best{68.90} & \best{17.22} \\
\bottomrule
\end{tabular}
\end{table}

Report distillation primarily improves finding classification, complementing conditional alignment's identification gain; intervals for every component are in the supplementary material.

\paragraph{Pairing and matching controls.}
\label{sec:exp-controls}
Shuffling image-ECG pairs reduces matched identification to near chance while retaining finding-classification gains.
With the stream fixed, report, age, and sex matching improves identification over random, report-only, and image-matched negatives, while its increment over age and sex alone is inconclusive (supplementary material).

\paragraph{Official ECG validation.}
On the official ECG validation split, \core improves identification over marginal-only by \dci{+4.47}{0.28}{8.79} points on CXR-MAE and \dci{+1.54}{-1.92}{5.19} on RAD-DINO, whose interval includes zero (supplementary material).
Separate snapshot and stream validation runs preclude a paired stream-increment test.

\subsection{Learning from Longitudinal ECGs}
\label{sec:exp-stream}

The stream improves ECG screening and adds approximately one zero-shot identification point on both backbones, with paired intervals above zero (\cref{tab:ablation}).
It also improves the $40$k-label identification probe.
The gain comes from how the extra ECGs are used, not only from having more of them.
Averaging the same additional ECGs without time conditioning lowers identification by \dci{-1.89}{-2.70}{-1.09} relative to snapshot-only training, whereas time-conditioned heads keep the added-information gain and improve identification by \dci{+2.84}{1.98}{3.71} over averaging.

\paragraph{Persistent physiology.}
On RAD-DINO, the zero-offset readout agrees more closely with ECGs throughout the surrounding month than \core w/o stream (\cref{fig:stream}a).
We define persistent physiology as the time-weighted mean of other ECGs within $\pm30$ days, and the state residual as the paired measurement minus that mean.
Against frozen features, \core improves persistent-target prediction by about $1.2$ $R^2$ points on each backbone (from $4.2$ to $5.3$ on RAD-DINO and $5.4$ on CXR-MAE, about $28\%$ relative); residual contrasts include zero (\cref{fig:stream}b).
The pattern persists after excluding ECGs within three days of the paired recording, although averaging also smooths measurement noise.

\paragraph{Temporal design and costs.}
Replacing learned decay with an independently fitted value changes scores by at most $0.02$ points (\cref{fig:stream}c).
The stream adds ECG-supervised images and trainable parameters; its cost is reported in the supplementary material.
It improves laboratory flags and values on both encoders, while event gains are supported on RAD-DINO and inconclusive on CXR-MAE.

\begin{figure*}[t]
\centering
\includegraphics[width=0.9\textwidth]{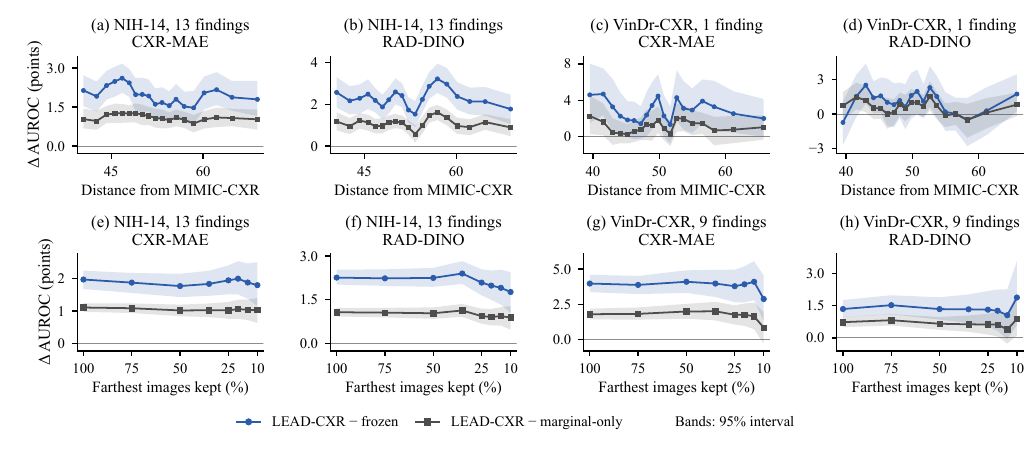}
\vspace{-1.0em}
\caption{\textbf{Transfer far from MIMIC-CXR.}
Panels compare AUROC gains over frozen features and marginal-only in sliding windows of $10\%$ of external images (a to d) and increasingly distant subsets (e to h).
Bands show $95\%$ bootstrap CIs.}
\label{fig:ood-distance}
\end{figure*}

\begin{figure*}[t]
\centering
\includegraphics[width=0.9\textwidth]{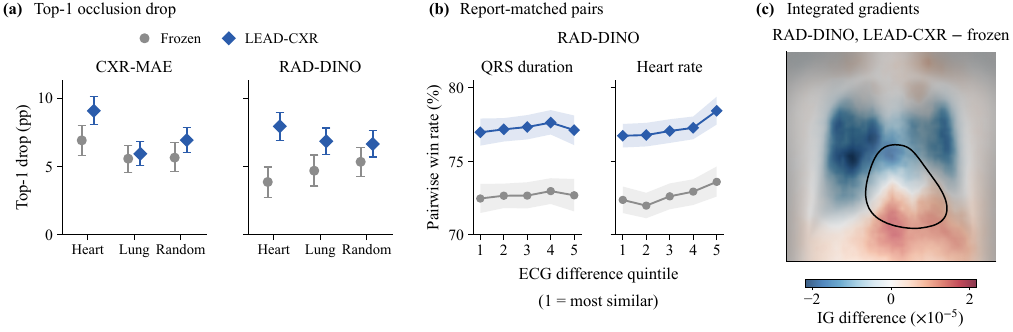}
\vspace{-1.0em}
\caption{\textbf{Cardiac-region evidence.}
Panels compare identification drops under occlusion (points), pairwise wins by ECG difference, and integrated-gradients attribution for \core $-$ frozen features.
Bars and bands show 95\% patient-cluster CIs.}
\vspace{-0.9em}
\label{fig:interp}
\end{figure*}

\subsection{Transfer Far from the Training Distribution}
\label{sec:exp-shift}

\core retains gains over frozen features on external images farthest from MIMIC-CXR (\cref{fig:ood-distance}).
We measure distance from $25{,}000$ MIMIC-CXR training images using Mahalanobis distance~\cite{lee2018mahalanobis} in Inception features~\cite{szegedy2016inception}, since CXR models can degrade across sites~\cite{zech2018variable}.
Dataset-level FID~\cite{heusel2017gans} and the medical-imaging FRD~\cite{konz2026frechet} are reported in the supplementary material.
RAD-DINO and CXR-MAE use five matched seeds; $1{,}000$ bootstrap draws hold trained runs fixed.

On the farthest $10\%$ of NIH-14 images, gains over frozen features are \dci{+1.77}{1.06}{2.45} AUROC points on RAD-DINO and \dci{+1.80}{1.15}{2.50} on CXR-MAE.
Gains over marginal-only are \dci{+0.89}{0.48}{1.28} and \dci{+1.03}{0.63}{1.40}.
On VinDr-CXR, gains over frozen features are \dci{+1.88}{0.58}{3.56} and \dci{+2.88}{1.30}{4.54}; over marginal-only, RAD-DINO gains \dci{+0.87}{0.12}{1.81}, while CXR-MAE's interval includes zero.
The farthest-$10\%$ gain over frozen features holds on all $13$ backbones for NIH-14 and VinDr-CXR and on $10$ of $13$ for CheXchoNet (per-backbone results in the supplementary material).

Gains show no consistent trend with distance: $11$ of $12$ slopes on the main encoders include zero, and the remaining slope is negative.
The stream adds no established benefit on these external sets: pooled over $13$ backbones, its increments are \dci{-0.20}{-0.24}{-0.17} on NIH-14, \dci{-0.34}{-0.42}{-0.27} on VinDr-CXR, and \dci{+0.07}{-0.01}{0.15} on CheXchoNet.

\subsection{Cardiac-Region Evidence}
\label{sec:exp-why}

Heart occlusion~\cite{zeiler2014visualizing} causes a larger identification drop after \core than with frozen features, indicating greater reliance on cardiac-region evidence (\cref{fig:interp}a).
The additional drop is $4.1$ points on RAD-DINO and $2.2$ on CXR-MAE using the same 40k-label probes.
Equal-area lung and random occlusion serve as controls; heart-versus-lung contrasts are positive on both encoders.
Pairwise wins relate identification to ECG differences, and integrated gradients~\cite{sundararajan2017axiomatic} assign a larger attribution share to the cardiac region (\cref{fig:interp}b,c).
Attribution remains descriptive~\cite{adebayo2018sanity}.

\section{Conclusion}
\label{sec:conclusion}

Radiology reports offer limited supervision for heart rate, rhythm, and conduction timing, which ECGs measure directly.
\core distills longitudinal ECGs into pretrained CXR encoders through marginal and conditional alignment with time-conditioned heads.
It improves all eight downstream task groups over frozen features, enables label-efficient detection of echo-confirmed ventricular abnormalities, and better predicts persistent ECG traits, while inference requires only a CXR.

\paragraph{Limitations.}
Our evaluation covers a limited set of external cohorts and clinical tasks. Future work should assess LEAD-CXR across more institutions, patient populations, and clinical endpoints.


\bibliographystyle{style/icml2025}
\bibliography{999_reference}

\clearpage
\appendix
\renewcommand{\theHsection}{supp.\arabic{section}}
\renewcommand{\theHfigure}{supp.\arabic{figure}}
\renewcommand{\theHtable}{supp.\arabic{table}}
\setcounter{section}{0}
\setcounter{figure}{0}
\setcounter{table}{0}
\renewcommand{\thesection}{S\arabic{section}}
\renewcommand{\thefigure}{S\arabic{figure}}
\renewcommand{\thetable}{S\arabic{table}}
\newlength{\suppcolumnwidth}
\setlength{\suppcolumnwidth}{\columnwidth}
\begin{center}
\Large\textbf{Supplementary Material}
\end{center}

This supplement follows the main paper's evaluation and evidence.
\textbf{A. Setup and evaluation definitions} specify training and physiological readouts for the reported comparisons (\cref{sec:supp-implementation,sec:problem}).
\textbf{B. Theory} derives the conditional-loss bound that motivates report-matched negatives (\cref{sec:supp-proof}).
\textbf{C. Frozen-encoder survey} measures physiology beyond reports and heart geometry before adaptation (\crefrange{sec:exp-blind}{sec:supp-heartsize}).
\textbf{D. Physiology results} gives seed, target, pair, and reference comparisons supporting gains over frozen features (\crefrange{sec:supp-seeds}{sec:supp-reference}).
\textbf{E. Components and longitudinal supervision} separates objective contributions, sampling rules, and temporal effects, including stream costs (\crefrange{sec:supp-ablation}{sec:supp-scaling}).
\textbf{F. Clinical transfer} defines targets and reports downstream, label-efficiency, and auxiliary-task results (\crefrange{sec:supp-clinical-targets}{sec:supp-gen}).
\textbf{G. Generality} tests other backbones, teachers, report encoders, laboratory supervision (\crefrange{sec:supp-extra-comparisons}{sec:supp-lab}), and external images far from MIMIC-CXR (\cref{sec:supp-shift}).
\textbf{H. Validation and scope} reports the official ECG validation and limits of the available analyses (\cref{sec:exp-val,sec:supp-pending}).
\textbf{I. Interpretability} examines cardiac-region evidence and its limits (\crefrange{sec:supp-spatial}{sec:supp-attention}).

\paragraph{Naming.}
\core denotes the time-conditioned method; \core w/o stream uses snapshot ECGs within $24$ hours of imaging.
Marginal-only and marginal $+$ report are component ablations; frozen denotes the same pretrained encoder without distillation.
PaCX-MAE~\cite{liu2026pacx} denotes another baselines method (\cref{tab:pacxbench,tab:supp-pacxbench}).

\section*{A. Setup and Evaluation Definitions}

\section{Implementation and Evaluation Scope}
\label{sec:supp-implementation}

\paragraph{Training components.}
We adapt the image encoder through trainable adapters and keep the ECG teacher and report encoder frozen.
The heads for marginal alignment, conditional alignment, and teacher-feature regression have separate readouts.
Alongside ECG supervision, we use report similarity distillation, image-view consistency, and global-feature and patch-relation preservation.
The conditional weight is $1$.
Neighbor tables contain $64$ patients matched on sex and age within five years; each update samples $32$ conditional negatives.
We fix snapshot ECG pairing within each training seed and resample the longitudinal ECG at each update.
Sampling, fallback rules, decay initialization, and the time-conditioned design are specified in \cref{sec:supp-stream}.

\paragraph{Parameters and inference.}
Downstream probes use image features and discard the training heads.
For ECG readouts, the time-conditioned heads fold at zero offset into the snapshot inference shape.
\Cref{sec:supp-stream-cost} reports training parameter counts.

\paragraph{Three evaluation scopes.}
The frozen survey covers $15$ released encoders and characterizes physiological information across pretraining families.
Repeated-seed identification probes cover seven adapted backbones; a first-seed neighborhood analysis covers $13$.
The primary clinical evaluation covers RAD-DINO and CXR-MAE.
These studies cover different evaluation scopes and do not clinically validate all surveyed encoders.

\paragraph{Primary downstream evaluation.}
The eight groups cover $12$ radiographic findings, $9$ acute clinical tasks, $8$ EHR cardiac labels, $8$ abnormal laboratory flags, and $50$ continuous laboratory values.
They also include $4$ one-year events, Shenzhen tuberculosis classification, and VinDr-CXR classification.
AUROC is used for classification and $R^2$ for continuous laboratory values.
CheXchoNet is a separate label-efficiency study of echo-confirmed severe left ventricular hypertrophy or left ventricular dilation.
Its label fractions refer to training patients, not ECG-pairing availability.

\paragraph{Controls and auxiliary tasks.}
The full downstream ablations retain snapshot-only and marginal-only arms to distinguish total gains over frozen features from gains due to individual components.
Shuffled-pair controls test the role of patient-specific supervision.
The additional PaCX-MAE benchmark uses its own probe code and protocol, separately from the primary clinical evaluation.
We retain segmentation, language generation, visual question answering, detection, and a laboratory-panel teacher as auxiliary analyses.
These analyses do not establish general clinical or VLM improvement.

\FloatBarrier

\section{Physiology Evaluation Protocols}
\label{sec:problem}

\paragraph{Question and context.}
Let $z=F_\theta(x)$ be a CXR representation and $s=(r,d)$ its radiology report and demographics, comprising age and sex.
We measure whether $z$ improves prediction of ECG-derived physiology beyond a probe on $s$.
This operational definition concerns information beyond the chosen report embedding and demographic variables.
It does not establish that a finding is absent from the complete report or invisible to a radiologist.
The term \emph{known semantics} in the theoretical analysis refers to this context.

\paragraph{Data and ECG targets.}
We pair MIMIC-CXR-JPG images and reports with MIMIC-IV-ECG recordings acquired within $24$ hours before or after imaging~\cite{johnson2019mimic,johnson2019jpg,gow2023mimicecg}.
The cohort contains $118{,}816$ paired image-report-ECG triplets among $368{,}960$ training images from $44{,}342$ patients.
A patient-level development split holds out $10\%$ of paired training patients from encoder training.
The eight continuous measurements are heart rate, PR, QRS, QT, QTc, and the P, QRS, and T axes.
The eleven binary statements include atrial fibrillation or flutter, sinus tachycardia, sinus bradycardia, left ventricular hypertrophy, right and left bundle branch block, and first-degree atrioventricular block.
They also include paced rhythm, low voltage, long QT, and ST-T abnormality.
These targets come from machine ECG measurements and statements.

\paragraph{Added predictive information.}
For each encoder and target, we fit a context-only probe on report embeddings, age, and sex.
We also fit an augmented probe that receives image features alongside this context.
We report the held-out difference in $R^2$ for continuous targets and AUROC for binary statements.
The mean over targets is a descriptive aggregate of these two score types, not an estimate of information in bits.
The frozen survey uses $19{,}115$ held-out rows from $7{,}098$ patients.
Distilled-encoder evaluation uses development patients only, with $9{,}285$ rows from $3{,}525$ patients.
The frozen survey and distilled-encoder evaluations therefore use different sets of rows.
Comparisons use paired summaries.

\paragraph{Report-blind pairs.}
We pair each held-out image with its nearest report neighbor from another patient.
We require report-embedding cosine similarity at least $0.98$, the same sex, and age within five years.
The development evaluation contains $2{,}182$ pairs.
We retain a pair for a target when continuous values differ by at least $0.5$ standard deviations or binary values are discordant.
We then score whether the probe ranks the patients correctly.
Accuracy averages over the $19$ targets.
Report, age, and sex alone achieve $52.1\%$.
Near-identical embeddings approximate report matching rather than exact semantic equivalence.

\paragraph{Report-matched identification.}
The model selects the patient's ECG from $16$ candidates whose associated images have similar reports and matched age and sex.
Chance accuracy is $6.25\%$.
An identification probe is trained on image features with $1$k or $40$k probe-training labels.
For encoders with an ECG alignment head, zero-shot identification instead uses that head without training an identification probe.
The two readouts are reported separately.

\paragraph{Share of an ECG-supervised reference.}
We fine-tune RAD-DINO end to end on all $19$ ECG labels of non-development patients, using $107{,}035$ images and two seeds.
The frozen survey normalizes added predictive information by this shared reference.
For within-backbone CXR-MAE comparisons, a CXR-MAE reference uses the same training recipe.
We call these models \emph{ceilings}.
They are empirical supervised references rather than mathematical upper bounds.
A share above $100\%$ is possible and does not prove that all recoverable physiology has been learned.
We report target eligibility and ratio aggregation in \cref{tab:supp-ceiling}.

\paragraph{Statistics.}
We use $2{,}000$ patient-cluster bootstrap draws to obtain percentile $95\%$ intervals.
For paired comparisons, draws are shared across arms and pooled contrasts average same-seed differences.
Reported intervals do not adjust for testing multiple targets.
All scaled scores and differences are multiplied by $100$.

\FloatBarrier

\section*{B. Theory}

\section{Conditional Contrastive Bound}
\label{sec:supp-proof}
Fix a value $s$ of the known semantics. Draw $(z,e_0)\sim p(z,e\mid s)$ and $e_1,\dots,e_K$ independently from
$p(e\mid s)$. Let $q_0=\exp(g(z,e_0))/\sum_{j=0}^{K}\exp(g(z,e_j))$ for a critic $g$. Then
$\mathcal{L}_c=-\log q_0$ in expectation over images with semantics $s$.

(a) Conditioned on $s$, this is the InfoNCE setting of~\cite{cpc} for the joint law $p(z,e\mid s)$, with $K$
negatives from its marginal $p(e\mid s)$. This gives $I(Z;E\mid S{=}s)\geq\log(K{+}1)-\mathbb{E}[\mathcal{L}_c\mid s]$.
Averaging over $s$ gives (a), since $I(Z;E\mid S)=\mathbb{E}_s\,I(Z;E\mid S{=}s)$.

(b) If $Z$ is independent of $E$ given $S$, then given $(z,s)$ the positive $e_0$ is also drawn from $p(e\mid s)$,
independently of the negatives. Thus $e_0,\dots,e_K$ are exchangeable given $(z,s)$. The softmax weights
$q_0,\dots,q_K$ then have equal conditional means. Since they sum to one,
$\mathbb{E}[q_0\mid z,s]=1/(K{+}1)$. By Jensen's inequality,
$\mathbb{E}[\mathcal{L}_c\mid z,s]=\mathbb{E}[-\log q_0\mid z,s]\geq-\log\mathbb{E}[q_0\mid z,s]=\log(K{+}1)$.
Averaging over $(z,s)$ gives (b). A feature $z=\phi(s)$ satisfies the condition, so no feature of the known
semantics alone can lower $\mathcal{L}_c$ below chance level. With negatives from $p(e)$, exchangeability fails
whenever $p(e\mid s)\neq p(e)$. This allows the marginal loss to reward features of $s$.

In training, we use ECGs from patients matched on report, sex and age band as negatives. This approximates
sampling from $p(e\mid s)$. The results in \cref{fig:negatives} compare approximations to this sampling rule.

\FloatBarrier

\section*{C. Frozen-Encoder Survey}

\section{Frozen-Encoder Survey}
\label{sec:exp-blind}

\begin{figure}[!htbp]
\setlength{\columnwidth}{\suppcolumnwidth}
\centering
\includegraphics[width=0.7\columnwidth]{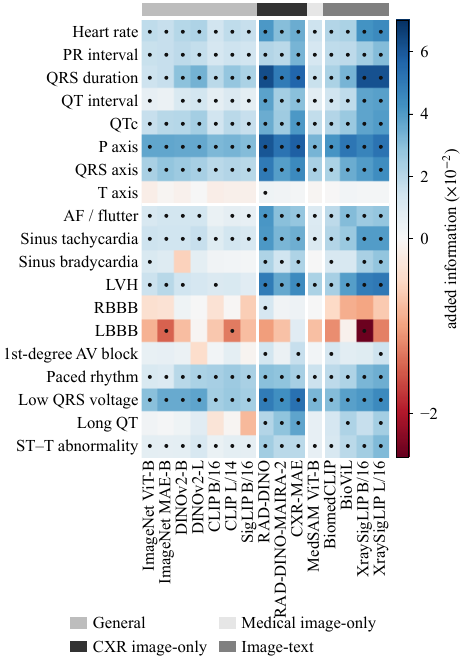}
\caption{\textbf{ECG Prediction Beyond Reports.} Colours show added $R^2$ or AUROC beyond report, age, and sex ($\times 10^{-2}$). Dots mark $95\%$ CIs excluding zero.}
\label{fig:blindspot}
\end{figure}

\begin{table*}[!htbp]
\centering
\caption{\textbf{Frozen-Encoder Survey.} Scores compare frozen features beyond report, age, and sex, in percent. Bold and underlining mark the best and second-best encoders.}
\label{tab:leader}
\label{tab:ceiling}
\small
\setlength{\tabcolsep}{3pt}
\begin{tabular}{@{}lccccc@{}}
\toprule
Encoder & Info & Pairs & Ceil. & ID$_{1k}$ & ID$_{40k}$ \\
\midrule
\multicolumn{6}{@{}l}{\emph{General-domain}} \\
\quad ImageNet ViT-B~\cite{deng2009imagenet,dosovitskiy2020image}
& 1.15 & 57.0 & 33.31 & 8.64 & 16.72 \\
\quad ImageNet MAE~\cite{he2022masked}
& 1.55 & 57.5 & 40.06 & 9.48 & 17.99 \\
\quad DINOv2-B~\cite{oquab2023dinov2}
& 1.42 & 57.7 & 39.54 & 9.74 & 17.27 \\
\quad DINOv2-L~\cite{oquab2023dinov2}
& 1.70 & 57.6 & 46.34 & 9.31 & 18.67 \\
\quad CLIP-B/16~\cite{radford2021learning}
& 0.87 & 57.3 & 29.03 & 8.66 & 15.93 \\
\quad CLIP-L/14~\cite{radford2021learning}
& 1.16 & 57.7 & 31.98 & 8.88 & 16.64 \\
\quad SigLIP-B/16~\cite{zhai2023sigmoid}
& 1.03 & 57.6 & 32.00 & 8.74 & 15.91 \\
\midrule
\multicolumn{6}{@{}l}{\emph{Medical image-only}} \\
\quad MedSAM~\cite{ma2024segment}
& 1.22 & 56.8 & 31.56 & 8.49 & 16.37 \\
\midrule
\multicolumn{6}{@{}l}{\emph{Medical image-text}} \\
\quad BiomedCLIP~\cite{zhang2025multimodal}
& 1.72 & 57.7 & 46.65 & 9.60 & 19.05 \\
\quad BioViL~\cite{boecking2022making}
& 2.10 & 59.1 & 54.64 & 10.35 & 23.12 \\
\quad XraySigLIP-B~\cite{chen2024vision}
& 2.57 & 60.7 & 68.68 & 10.46 & 21.14 \\
\quad XraySigLIP-L~\cite{chen2024vision}
& \second{3.09} & \second{61.2} & 78.54 & \best{11.44} & \second{23.57} \\
\midrule
\multicolumn{6}{@{}l}{\emph{CXR-specialized}} \\
\quad RAD-DINO~\cite{perez2025exploring}
& \best{3.14} & 60.3 & \second{79.11} & 10.52 & 21.82 \\
\quad RAD-DINO-MAIRA-2~\cite{bannur2024maira}
& 2.93 & 59.2 & 67.31 & 10.12 & 22.14 \\
\quad CXR-MAE~\cite{xiao2023delving}
& 3.08 & \best{61.3} & \best{82.01} & \second{11.31} & \best{26.12} \\
\bottomrule
\end{tabular}
\end{table*}

Info is mean added information over $19$ ECG targets; Pairs is report-blind pair accuracy; Ceil. is the share of the shared RAD-DINO supervised reference; ID denotes identification probes at each label budget. These metrics are defined in \cref{sec:problem}.

We evaluate 15 frozen encoders in four families (\cref{tab:leader}): general-domain~\cite{deng2009imagenet,he2022masked,oquab2023dinov2,radford2021learning,zhai2023sigmoid},
medical image-only~\cite{ma2024segment}, medical image-text~\cite{zhang2025multimodal,boecking2022making,chen2024vision} and CXR-specialized~\cite{perez2025exploring,bannur2024maira,xiao2023delving}.

\paragraph{Frozen features add predictive information.}
All 15 encoders carry ECG information beyond report embeddings, age, and sex (\cref{fig:blindspot}).
On RAD-DINO, added predictive information is significant for 18 of 19 targets (QRS \dci{+6.21}{4.45}{7.94}).
Without device mentions, 17 of 19 remain significant.

\paragraph{Report-trained encoders do not lead in added information.}
CXR-specialized encoders lead in added information (2.93\% to 3.14\%). General-domain encoders reach at most 1.70.
Report-trained XraySigLIP-L (3.09) is close to RAD-DINO (3.14) but does not exceed it.

\paragraph{Frozen encoders recover part of a supervised reference.}
Frozen encoders reach at most about 82\% of the shared RAD-DINO ECG-supervised reference. General-domain encoders
reach 29 to 46\%. The main paper compares each adapted encoder with its frozen features.
Results normalized by the supervised reference are in \cref{tab:supp-ceiling}.

The MAIRA-2 row denotes the released image encoder associated with that report-generation model.
Its inclusion in the CXR-specialized group does not imply exclusively image-only training.

\FloatBarrier

\section{Encoder Families}
\label{sec:supp-blind}

\begin{figure}[!htbp]
\setlength{\columnwidth}{\suppcolumnwidth}
\centering
\includegraphics[width=0.5\columnwidth]{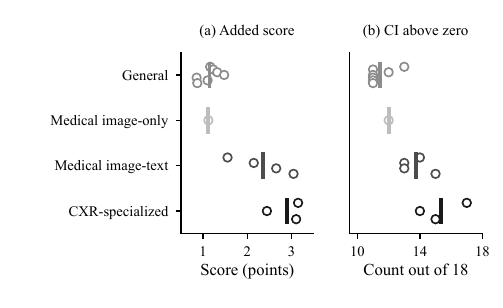}
\caption{\textbf{Frozen-Encoder Families.} Panels show mean added ECG information and targets with a $95\%$ CI above zero. Circles denote encoders and vertical marks family means.}
\label{fig:supp-families}
\end{figure}

The family analysis (\cref{fig:supp-families}) uses an $18$-target evaluation, separate from the $19$-target survey in \cref{tab:leader}.
Both analyses evaluate frozen features.
\FloatBarrier

\section{Heart-Size Control}
\label{sec:supp-heartsize}

\begin{figure*}[!htbp]
\centering
\includegraphics[width=\textwidth]{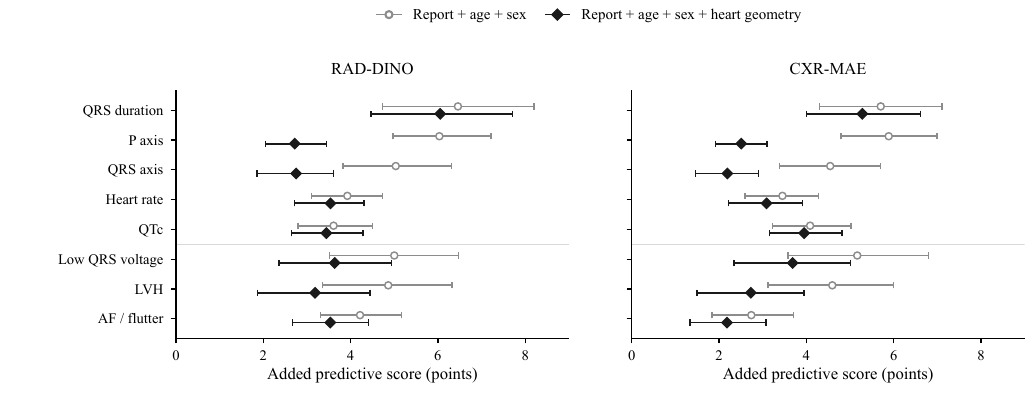}
\caption{\textbf{Heart-Size Control.} Circles use report and demographic context; blue diamonds also control for heart geometry. Scores are added $R^2$ or AUROC ($\times100$), with $95\%$ CIs.}
\label{fig:supp-heartsize}
\end{figure*}

We add cardiothoracic ratio and heart-mask geometry to the baseline probe (\cref{fig:supp-heartsize}).
Scores use $\Delta R^2$ for the first five targets and $\Delta$AUROC for the last three.
RAD-DINO retains \vci{6.05}{4.46}{7.70} points of added $R^2$ for QRS duration, so heart size does not account for all of this signal.
\FloatBarrier

\section*{D. Physiology Results}

\section{Main Results Per Seed}
\label{sec:supp-seeds}

\begin{figure*}[!htbp]
\centering
\includegraphics[width=\textwidth]{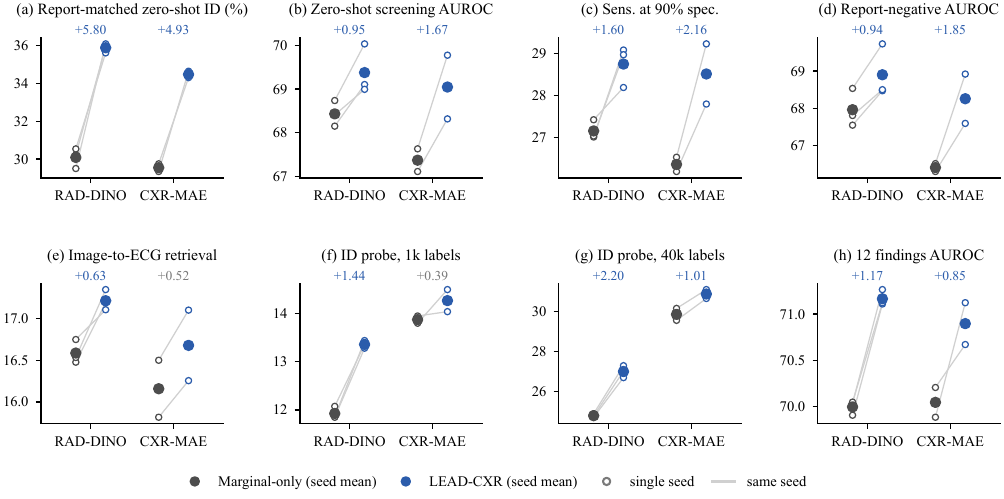}
\caption{\textbf{Per-Seed ECG Comparison.} Filled markers show seed means and open markers individual seeds; lines join matched seeds. Paired differences are in points, blue when the $95\%$ CI excludes zero.}
\label{fig:supp-mainresult}
\end{figure*}

\Cref{fig:supp-mainresult} compares \core with marginal-only across seeds; \cref{tab:main,tab:supp-main} compare frozen features.
On RAD-DINO, zero-shot identification gains are $+5.73$, $+5.07$, and $+6.59$ points, with a pooled gain of \dci{+5.80}{4.74}{6.83}.
Adding the stream contributes \dci{+1.03}{0.51}{1.55}.
Frozen encoders have no ECG head, so their identification comparison uses probes on $z$.
\FloatBarrier

\section{Physiology Beyond Reports}
\label{sec:supp-physiology}

\begin{figure*}[!htbp]
\centering
\includegraphics[width=\textwidth]{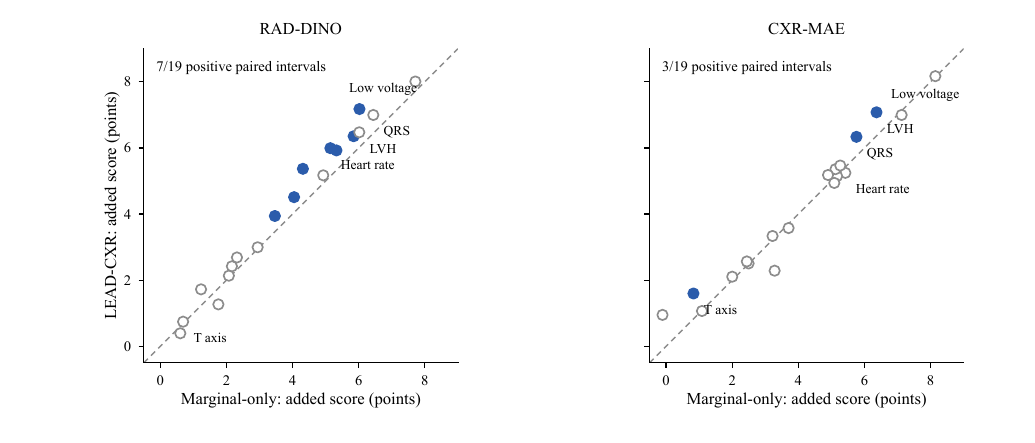}
\caption{\textbf{Per-Target Physiology.} Each target compares marginal-only ($x$) with \core ($y$), using added $R^2$ or AUROC ($\times100$). Blue points have a paired $95\%$ CI above zero; the diagonal marks equality.}
\label{fig:supp-physiology}
\end{figure*}

On development patients, \core improves added information over frozen features on both backbones (\cref{tab:supp-main}).
Paired intervals are above zero on 12 of 19 ECG targets on RAD-DINO and 11 on CXR-MAE, and below zero on none.

\Cref{fig:supp-physiology} compares \core with marginal-only. Marginal-only reaches 3.85 points on RAD-DINO;
\core w/o stream reaches 4.04. \core $-$ marginal-only is \dci{+0.38}{0.22}{0.54} on RAD-DINO and
\dci{+0.14}{-0.03}{0.30} on CXR-MAE. The intervals are above zero on 7 and 3 targets, respectively.
The stream changes added information by \dci{+0.18}{0.10}{0.26} on RAD-DINO and \dci{+0.03}{-0.06}{0.12} on CXR-MAE.
\FloatBarrier

\section{Report-Blind Pair Comparisons}
\label{sec:supp-pairs}

Report-blind pairs follow \cref{sec:problem}, using $2{,}182$ development pairs and an anchor-patient bootstrap.
Only per-seed RAD-DINO values are available for marginal $+$ report, so its pooled score is not reported.
\core improves over frozen features on both encoders, but neither interval establishes an advantage over marginal-only (\cref{tab:supp-pairs}).
Relative to \core w/o stream, accuracy changes by \dci{+0.64}{0.09}{1.17} on RAD-DINO and \dci{+0.34}{-0.34}{1.05} on CXR-MAE.
\begin{table}[!htbp]
\centering
\caption{\textbf{Report-Blind Pairs.} Entries show ranking accuracy (\%) and paired differences with $95\%$ CIs. Bold marks the largest score per backbone.}
\label{tab:supp-pairs}
\footnotesize
\setlength{\tabcolsep}{2pt}
\begin{tabular}{@{}lcc@{}}
\toprule
Features & RAD-DINO & CXR-MAE \\
\midrule
Report $+$ age $+$ sex & \multicolumn{2}{c}{52.1} \\
Frozen & 60.3 & 61.3 \\
Marginal-only & 61.6 & \best{63.7} \\
\core w/o stream & 61.8 & 62.7 \\
\oursrow \core & \best{62.5} & 63.0 \\
\midrule
\core $-$ frozen & \dci{+2.14}{0.86}{3.47} & \dci{+1.66}{0.22}{3.04} \\
\core $-$ marginal-only & \dci{+0.84}{-0.00}{1.71} & \dci{-0.66}{-1.67}{0.39} \\
\bottomrule
\end{tabular}
\end{table}
\FloatBarrier

\section{Main Physiology Confidence Intervals}
\label{sec:supp-ci}

\Cref{tab:supp-main} expands \cref{tab:main}: Info is added information, Pairs is pair accuracy, Ceil. is the supervised-reference share, ID is a probe on $z$, and ZS is zero-shot identification.
The paired \core minus frozen gains in added information are \dci{+1.08}{0.81}{1.35} and \dci{+1.13}{0.81}{1.42} for RAD-DINO and CXR-MAE.
\begin{table*}[!htbp]
\centering
\caption{\textbf{Main Physiology Scores With Intervals.} Frozen and \core scores are scaled by $100$, with $95\%$ CIs where available; n/a denotes an absent zero-shot head.}
\label{tab:supp-main}
\small
\setlength{\tabcolsep}{3pt}
\begin{tabular}{@{}lcccccc@{}}
\toprule
Encoder & Info & Pairs & Ceil. & ID$_{1k}$ & ID$_{40k}$ & ZS \\
\midrule
\multicolumn{7}{@{}l}{\emph{RAD-DINO}} \\
Frozen & \vci{3.14}{2.65}{3.59} & \vci{60.3}{58.6}{61.9} & \vci{79.11}{68.23}{112.65} & 10.52 & 21.82 & n/a \\
\oursrow \core & \vci{4.22}{3.64}{4.73} & 62.5 & \vci{104.69}{93.77}{138.99} & 13.36 & 27.00 & 35.88 \\
\midrule
\multicolumn{7}{@{}l}{\emph{CXR-MAE}} \\
Frozen & \vci{3.08}{2.57}{3.55} & \vci{61.3}{59.7}{62.9} & \vci{73.86}{62.08}{89.68} & 11.31 & 26.12 & n/a \\
\oursrow \core & \vci{4.21}{3.63}{4.74} & 63.0 & \vci{95.81}{86.86}{112.50} & 14.27 & 30.86 & 34.47 \\
\bottomrule
\end{tabular}
\end{table*}
\FloatBarrier

\section{ECG-Supervised Reference Shares}
\label{sec:supp-reference}

The mean reference share uses 15 eligible targets for RAD-DINO and 16 for CXR-MAE (\cref{tab:supp-ceiling}).
Continuous and binary columns use ratios of sums; direct readout probes the supervised model's predictions.
Unlike \cref{tab:leader}, each backbone uses its own ECG-supervised reference.
The paired \core minus frozen shares are \dci{+25.57}{17.23}{35.52} and \dci{+21.95}{13.65}{33.35}.
RAD-DINO's interval includes 100\%, which does not establish equivalence to its reference.
A CXR-MAE advantage over marginal-only remains uncertain (\dci{-0.56}{-15.09}{4.58}).
\begin{table*}[!htbp]
\centering
\caption{\textbf{Share of an ECG-Supervised Reference.} Entries show mean eligible-target ratios and ratios of sums for continuous and binary targets (\%), with $95\%$ CIs. Each backbone uses its own supervised reference.}
\label{tab:supp-ceiling}
\small
\setlength{\tabcolsep}{3pt}
\begin{tabular}{@{}lccc@{}}
\toprule
Encoder & Mean ratio & Continuous & Binary \\
\midrule
\multicolumn{4}{@{}l}{\emph{RAD-DINO}} \\
Frozen & \vci{79.11}{68.23}{112.65} & \vci{81.21}{73.36}{90.27} & \vci{75.83}{65.32}{86.29} \\
Marginal-only & \vci{95.24}{86.15}{130.51} & \vci{96.61}{89.52}{105.10} & \vci{93.27}{84.32}{102.92} \\
\core w/o stream & \vci{99.99}{88.49}{131.99} & \vci{100.92}{93.93}{109.93} & \vci{99.02}{90.99}{107.96} \\
\oursrow \core & \vci{104.69}{93.77}{138.99} & \vci{105.44}{98.27}{114.63} & \vci{103.36}{95.48}{111.90} \\
Ceiling, direct readout & \vci{99.91}{86.73}{113.51} & \vci{97.03}{91.72}{102.47} & \vci{105.50}{98.12}{113.38} \\
\midrule
\multicolumn{4}{@{}l}{\emph{CXR-MAE}} \\
Frozen & \vci{73.86}{62.08}{89.68} & \vci{78.50}{70.41}{87.73} & \vci{69.82}{58.31}{81.64} \\
Marginal-only & \vci{96.37}{87.09}{120.42} & \vci{97.92}{89.96}{106.99} & \vci{96.72}{88.55}{106.00} \\
\core w/o stream & \vci{95.74}{86.87}{113.89} & \vci{100.19}{92.12}{110.41} & \vci{96.90}{88.30}{107.27} \\
\oursrow \core & \vci{95.81}{86.86}{112.50} & \vci{99.76}{91.58}{109.58} & \vci{97.80}{89.25}{107.44} \\
Ceiling, direct readout & \vci{101.50}{95.32}{121.74} & \vci{100.05}{96.39}{104.15} & \vci{102.01}{95.47}{109.50} \\
\bottomrule
\end{tabular}
\end{table*}
\FloatBarrier

\section*{E. Components and Longitudinal Supervision}

\section{Component Increments}
\label{sec:supp-ablation}

We define $\Delta_r$ as marginal $+$ report minus marginal-only, $\Delta_c$ as \core w/o stream minus marginal $+$ report, and $\Delta_{\mathrm{stream}}$ as \core minus \core w/o stream.
RAD-DINO uses three seeds and CXR-MAE two.
The report loss improves finding classification without an established identification gain.
Conditional alignment accounts for most of the identification gain; the stream adds to it on both backbones (\cref{tab:supp-attrib}).
These gains do not hold for every physiology metric.
\begin{table*}[!htbp]
\centering
\caption{\textbf{Report, Conditional, and Stream Increments.} Columns show paired component differences in points with $95\%$ CIs. The stream contrast adds coverage and time conditioning.}
\label{tab:supp-attrib}
\small
\setlength{\tabcolsep}{3pt}
\renewcommand{\dci}[3]{\shortstack{$#1$\\{\scriptsize[$#2$,\,$#3$]}}}
\begin{tabular}{@{}lcccccc@{}}
\toprule
& \multicolumn{3}{c}{RAD-DINO} & \multicolumn{3}{c}{CXR-MAE} \\
\cmidrule(lr){2-4}\cmidrule(l){5-7}
Metric & $\Delta_r$ & $\Delta_c$ & $\Delta_{\mathrm{stream}}$ & $\Delta_r$ & $\Delta_c$ & $\Delta_{\mathrm{stream}}$ \\
\midrule
Report-matched ID & \dci{+0.20}{-0.15}{0.60} & \dci{+4.56}{3.50}{5.56} & \dci{+1.03}{0.51}{1.55} & \dci{-0.45}{-0.94}{0.03} & \dci{+4.30}{3.16}{5.40} & \dci{+1.08}{0.48}{1.70} \\
Screening AUROC & \dci{-0.06}{-0.19}{0.08} & \dci{+0.23}{0.13}{0.33} & \dci{+0.77}{0.56}{0.97} & \dci{-0.31}{-0.54}{-0.08} & \dci{+0.60}{0.42}{0.77} & \dci{+1.39}{1.13}{1.63} \\
Sens.~at 90\% spec. & \dci{+0.36}{0.03}{0.69} & \dci{+0.35}{0.06}{0.63} & \dci{+0.89}{0.43}{1.35} & \dci{-0.15}{-0.63}{0.32} & \dci{+0.69}{0.29}{1.09} & \dci{+1.62}{1.07}{2.17} \\
Added AUROC & \dci{-0.08}{-0.15}{-0.02} & \dci{+0.19}{0.14}{0.24} & \dci{+0.47}{0.34}{0.59} & \dci{-0.09}{-0.18}{0.00} & \dci{+0.21}{0.13}{0.29} & \dci{+0.49}{0.36}{0.62} \\
Report-negative AUROC & \dci{-0.03}{-0.26}{0.20} & \dci{+0.31}{0.18}{0.44} & \dci{+0.66}{0.29}{0.98} & \dci{-0.25}{-0.57}{0.07} & \dci{+0.84}{0.59}{1.12} & \dci{+1.26}{0.88}{1.62} \\
Retrieval partial $r$ & \dci{-0.10}{-0.47}{0.26} & \dci{+0.40}{0.11}{0.70} & \dci{+0.33}{-0.12}{0.76} & \dci{-0.39}{-0.89}{0.13} & \dci{+0.17}{-0.26}{0.61} & \dci{+0.74}{0.23}{1.22} \\
ID probe on $z$, $n{=}$1k & \dci{+0.19}{-0.13}{0.51} & \dci{+0.80}{0.51}{1.09} & \dci{+0.45}{0.17}{0.71} & \dci{-0.15}{-0.58}{0.24} & \dci{+0.31}{-0.07}{0.66} & \dci{+0.24}{-0.08}{0.57} \\
ID probe on $z$, $n{=}$40k & \dci{+0.38}{-0.14}{0.87} & \dci{+1.18}{0.71}{1.65} & \dci{+0.64}{0.21}{1.07} & \dci{-0.19}{-0.81}{0.41} & \dci{+0.60}{0.05}{1.13} & \dci{+0.60}{0.15}{1.09} \\
12 findings, macro AUROC & \dci{+1.49}{1.10}{1.87} & \dci{-0.12}{-0.41}{0.13} & \dci{-0.20}{-0.45}{0.06} & \dci{+1.75}{1.19}{2.28} & \dci{-0.43}{-0.79}{-0.06} & \dci{-0.46}{-0.79}{-0.12} \\
\bottomrule
\end{tabular}
\end{table*}
\FloatBarrier

\section{Absolute Component Scores}
\label{sec:supp-component-scores}

\Cref{tab:supp-ablation-ci} expands \cref{tab:ablation} with seed means for zero-shot identification (ZS), screening (Scr.), report-negative screening (Neg.), retrieval (Retr.), identification probes (ID), and findings (Find.).
Paired same-seed increments are in \cref{tab:supp-components-ci}; the contrast definitions follow \cref{sec:supp-ablation}.
\begin{table*}[!htbp]
\centering
\caption{\textbf{Absolute Component Scores.} Entries show seed-mean scores ($\times100$) on development patients.}
\label{tab:supp-ablation-ci}
\small
\setlength{\tabcolsep}{3pt}
\begin{tabular}{@{}lcccccc@{}}
\toprule
Encoder & ZS & Scr. & Neg. & Retr. & ID$_{40k}$ & Find. \\
\midrule
\multicolumn{7}{@{}l}{\emph{RAD-DINO}} \\
Marginal-only & 30.09 & 68.43 & 67.96 & 16.59 & 24.80 & 70.00 \\
Marginal $+$ report & 30.29 & 68.38 & 67.93 & 16.49 & 25.18 & 71.49 \\
\core w/o stream & 34.85 & 68.61 & 68.24 & 16.89 & 26.36 & 71.36 \\
\oursrow \core & 35.88 & 69.38 & 68.90 & 17.22 & 27.00 & 71.16 \\
\midrule
\multicolumn{7}{@{}l}{\emph{CXR-MAE}} \\
Marginal-only & 29.54 & 67.37 & 66.41 & 16.16 & 29.85 & 70.05 \\
Marginal $+$ report & 29.09 & 67.06 & 66.16 & 15.77 & 29.66 & 71.79 \\
\core w/o stream & 33.39 & 67.66 & 67.00 & 15.94 & 30.26 & 71.36 \\
\oursrow \core & 34.47 & 69.05 & 68.26 & 16.68 & 30.86 & 70.90 \\
\bottomrule
\end{tabular}
\end{table*}
\begin{table*}[!htbp]
\centering
\caption{\textbf{Paired Component Intervals.} Columns isolate report, conditional, and stream increments in points. Brackets show $95\%$ patient-cluster CIs for same-seed differences.}
\label{tab:supp-components-ci}
\small
\setlength{\tabcolsep}{3pt}
\begin{tabular}{@{}lccc@{}}
\toprule
Metric & Report & Conditional & Stream \\
\midrule
\multicolumn{4}{@{}l}{\emph{RAD-DINO}} \\
ZS & \dci{+0.20}{-0.15}{0.60} & \dci{+4.56}{3.50}{5.56} & \dci{+1.03}{0.51}{1.55} \\
Scr. & \dci{-0.06}{-0.19}{0.08} & \dci{+0.23}{0.13}{0.33} & \dci{+0.77}{0.56}{0.97} \\
Neg. & \dci{-0.03}{-0.26}{0.20} & \dci{+0.31}{0.18}{0.44} & \dci{+0.66}{0.29}{0.98} \\
Retr. & \dci{-0.10}{-0.47}{0.26} & \dci{+0.40}{0.11}{0.70} & \dci{+0.33}{-0.12}{0.76} \\
ID$_{40k}$ & \dci{+0.38}{-0.14}{0.87} & \dci{+1.18}{0.71}{1.65} & \dci{+0.64}{0.21}{1.07} \\
Find. & \dci{+1.49}{1.10}{1.87} & \dci{-0.12}{-0.41}{0.13} & \dci{-0.20}{-0.45}{0.06} \\
\midrule
\multicolumn{4}{@{}l}{\emph{CXR-MAE}} \\
ZS & \dci{-0.45}{-0.94}{0.03} & \dci{+4.30}{3.16}{5.40} & \dci{+1.08}{0.48}{1.70} \\
Scr. & \dci{-0.31}{-0.54}{-0.08} & \dci{+0.60}{0.42}{0.77} & \dci{+1.39}{1.13}{1.63} \\
Neg. & \dci{-0.25}{-0.57}{0.07} & \dci{+0.84}{0.59}{1.12} & \dci{+1.26}{0.88}{1.62} \\
Retr. & \dci{-0.39}{-0.89}{0.13} & \dci{+0.17}{-0.26}{0.61} & \dci{+0.74}{0.23}{1.22} \\
ID$_{40k}$ & \dci{-0.19}{-0.81}{0.41} & \dci{+0.60}{0.05}{1.13} & \dci{+0.60}{0.15}{1.09} \\
Find. & \dci{+1.75}{1.19}{2.28} & \dci{-0.43}{-0.79}{-0.06} & \dci{-0.46}{-0.79}{-0.12} \\
\bottomrule
\end{tabular}
\end{table*}
\FloatBarrier

\section{Head Readouts and Shuffled Controls}
\label{sec:supp-head-readouts}

\Cref{tab:supp-heads} uses RAD-DINO's first seed.
The \core rows use the conditional head $c$ for identification and marginal head $m$ for other readouts, evaluated at $\Delta t=0$.
Across three seeds, $c$ retains the identification gain over marginal-only (\dci{+5.80}{4.74}{6.83}) but lowers screening (\dci{-3.90}{-4.57}{-3.22}) and report-negative AUROC (\dci{-3.20}{-4.16}{-2.25}).
The marginal head retains the screening gain (\dci{+0.95}{0.67}{1.22}) but gives a smaller identification gain (\dci{+2.45}{1.86}{3.07}).
Shuffling reduces identification to near chance while retaining findings gains: shuffled minus \core is \dci{+0.51}{-0.06}{1.12} on RAD-DINO and \dci{+0.87}{0.11}{1.64} on CXR-MAE.
\begin{table*}[!htbp]
\centering
\caption{\textbf{Component Arms and Head Readouts.} RAD-DINO scores and $95\%$ CIs are in points. The last rows use one head for every task; frozen features have no zero-shot ECG head.}
\label{tab:supp-heads}
\footnotesize
\setlength{\tabcolsep}{3pt}
\begin{tabular}{@{}lcccccc@{}}
\toprule
Arm & Report-matched ID & Screening & Sens.~at 90\% spec. & Added AUROC & Report-negative & Retrieval $r$ \\
\midrule
Frozen & n/a & n/a & n/a & n/a & n/a & n/a \\
Marginal-only & \vci{30.22}{28.89}{31.53} & \vci{68.15}{67.14}{69.17} & \vci{27.01}{25.47}{28.67} & \vci{2.51}{2.11}{2.91} & \vci{67.55}{66.18}{68.92} & \vci{16.75}{15.41}{18.14} \\
Marginal $+$ report & \vci{30.09}{28.73}{31.44} & \vci{67.96}{66.94}{68.99} & \vci{27.36}{25.78}{29.08} & \vci{2.36}{1.97}{2.75} & \vci{67.46}{66.01}{68.84} & \vci{16.66}{15.31}{18.07} \\
\core w/o stream & \vci{34.69}{33.29}{36.06} & \vci{68.27}{67.28}{69.28} & \vci{27.75}{26.12}{29.45} & \vci{2.54}{2.14}{2.95} & \vci{68.05}{66.59}{69.44} & \vci{16.85}{15.53}{18.23} \\
\oursrow \core & \vci{35.95}{34.57}{37.33} & \vci{69.10}{68.11}{70.11} & \vci{29.09}{27.31}{30.85} & \vci{3.06}{2.59}{3.53} & \vci{68.47}{67.00}{69.88} & \vci{17.11}{15.77}{18.59} \\
\core@$m$ only & \vci{32.48}{31.15}{33.87} & \vci{69.10}{68.11}{70.11} & \vci{29.09}{27.31}{30.85} & \vci{3.06}{2.59}{3.53} & \vci{68.47}{67.00}{69.88} & \vci{17.11}{15.77}{18.59} \\
\core@$c$ only & \vci{35.95}{34.57}{37.33} & \vci{64.71}{63.71}{65.78} & \vci{23.58}{22.12}{25.30} & \vci{2.36}{1.98}{2.76} & \vci{64.82}{63.46}{66.18} & \vci{16.36}{15.07}{17.70} \\
\bottomrule
\end{tabular}
\end{table*}
\FloatBarrier

\section{Single-Head Control}
\label{sec:supp-design}

\paragraph{Conditional weight in a single head.}
This control uses the snapshot objective of \core w/o stream.
We train a shared ECG head on $\mathcal{L}_m+\lambda\mathcal{L}_c$ (RAD-DINO, one seed, shorter schedule).
Identification rises by $+1.78$, $+2.75$ and $+4.15$ points over marginal-only at $\lambda=0.25$, $0.5$ and $1$.
Screening AUROC falls by $-0.56$, $-1.05$ and $-1.63$, respectively.

\FloatBarrier

\section{Alternative Objectives and Matching Rules}
\label{sec:supp-baselines-main}

\begin{figure*}[!htbp]
\centering
\includegraphics[width=\textwidth]{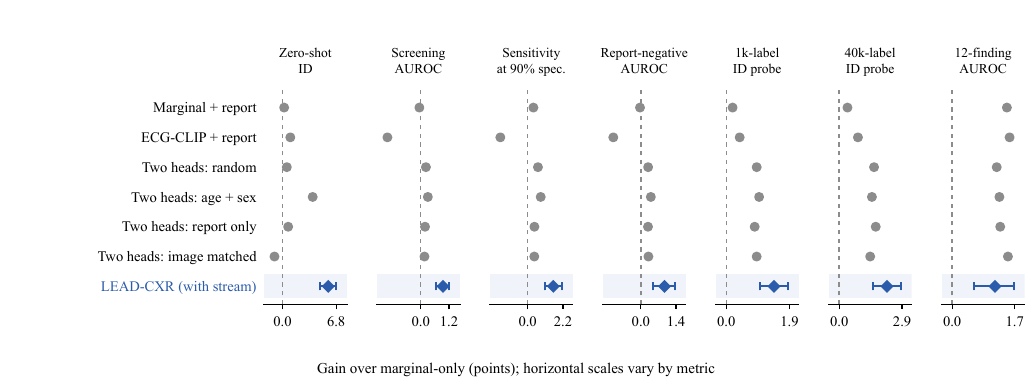}
\caption{\textbf{Objectives and Negative Rules.} Gray circles show comparison arms and blue diamonds \core, relative to marginal-only in points on separate scales. Error bars are $95\%$ CIs, available only for \core.}
\label{fig:negatives}
\label{fig:supp-baselines}
\end{figure*}

\core includes the stream; the initial comparison arms omit it.
All arms use three seeds except image-matched and report-only negatives, which use two paired seeds.
\Cref{fig:supp-baselines} shows separate metric scales.

\begin{table}[!htbp]
\centering
\caption{\textbf{Identification Under Alternative Objectives.} RAD-DINO identification accuracy is in percent; paired \core minus arm differences are in points with $95\%$ CIs. Bold marks the largest estimate; frozen features have no zero-shot ECG head.}
\label{tab:baselines}
\small
\setlength{\tabcolsep}{3pt}
\begin{tabular}{@{}lcc@{}}
\toprule
Arm & ID & \core $-$ arm \\
\midrule
Frozen & n/a & n/a \\
Marginal-only & 30.09 & \dci{+5.80}{4.74}{6.83} \\
Marginal $+$ report & 30.29 & \dci{+5.59}{4.53}{6.65} \\
\core w/o stream & 34.85 & \dci{+1.03}{0.51}{1.55} \\
\oursrow \core & \best{35.88} & n/a \\
\midrule
ECG-CLIP $+$ report & 31.07 & \dci{+4.81}{3.80}{5.80} \\
Two heads, random negatives & 30.63 & \dci{+5.25}{4.30}{6.22} \\
Two heads, image-matched negatives & 29.35 & \dci{+6.43}{5.43}{7.42} \\
Two heads, report-only negatives & 31.09 & \dci{+4.69}{3.71}{5.67} \\
Two heads, sex/age negatives & 33.90 & \dci{+1.98}{1.23}{2.73} \\
\bottomrule
\end{tabular}
\end{table}

\Cref{fig:supp-baselines,tab:baselines} compare additional objectives and negative-sampling rules. Against the
snapshot sex/age-matched variant, \core gains \dci{+0.78}{0.31}{1.24} in screening sensitivity,
\dci{+0.45}{0.16}{0.72} on the 1k probe and \dci{+0.69}{0.25}{1.13} on the 40k probe.
Against ECG-CLIP $+$ report, screening sensitivity improves by \dci{+3.29}{2.58}{3.98}, while findings
AUROC decreases by \dci{-0.40}{-0.78}{-0.01}. These comparisons include both the conditional objective
and the change in stream supervision.

\paragraph{Holding the stream fixed.}
We retrain the negative-rule variants with the stream to compare matching rules at fixed stream supervision (\cref{tab:matched-stream-control}). \core improves
identification over random, report-only and image-matched negatives by \dci{+4.18}{3.22}{5.11},
\dci{+3.20}{2.29}{4.12} and \dci{+4.78}{3.82}{5.72}, respectively. Its advantage over sex/age-matched negatives is not established
(\dci{+0.48}{-0.25}{1.22}); \core has lower screening AUROC (\dci{-0.12}{-0.17}{-0.07}). With the stream,
this experiment does not establish that report matching adds identification beyond sex and age matching.
The ideal conditional-sampling result in \cref{sec:supp-proof} does not itself establish an empirical gain
for every approximation to that sampling distribution.
\begin{table}[t]
\centering
\caption{\textbf{Matching with the stream held fixed.}
RAD-DINO identification accuracy ($\times100$) compares negative rules with the same stream supervision.
Bold marks larger estimates; arrows show paired gains, green when the $95\%$ CI is above zero and grey otherwise.}
\label{tab:matched-stream-control}
\small
\setlength{\tabcolsep}{4pt}
\begin{tabular}{@{}lc>{\columncolor{leadfill}}c@{}}
\toprule
Negatives & Alternative & \core \\
\midrule
Random patients & 31.70 & \textbf{35.88}\gain{4.18} \\
Report only & 32.58 & \textbf{35.78}\gain{3.20} \\
Image matched & 31.00 & \textbf{35.78}\gain{4.78} \\
Age and sex matched & 35.40 & \textbf{35.88}\gainns{0.48} \\
\bottomrule
\end{tabular}
\end{table}
\FloatBarrier

\section{Alternative-Objective Confidence Intervals}
\label{sec:supp-baseline-intervals}

\Cref{tab:supp-baselines} gives the paired contrasts for the snapshot reference arms.
These comparisons change objectives or matching rules together with stream supervision.
The fixed-stream comparison is described in \cref{sec:supp-baselines-main}.
\begin{table*}[!htbp]
\centering
\caption{\textbf{Alternative Objectives and Negative Rules.} Entries show \core minus snapshot reference arms on RAD-DINO in points, with $95\%$ patient-cluster CIs. These contrasts also change stream supervision.}
\label{tab:supp-baselines}
\small
\setlength{\tabcolsep}{3pt}
\begin{tabular}{@{}lcccc@{}}
\toprule
Reference & Report-matched ID & Screening & Report-negative & 12 findings \\
\midrule
Marginal-only & \dci{+5.80}{4.74}{6.83} & \dci{+0.95}{0.67}{1.22} & \dci{+0.94}{0.49}{1.37} & \dci{+1.17}{0.61}{1.68} \\
Marginal $+$ report & \dci{+5.59}{4.53}{6.65} & \dci{+1.00}{0.75}{1.25} & \dci{+0.97}{0.57}{1.36} & \dci{-0.32}{-0.81}{0.14} \\
ECG-CLIP $+$ report & \dci{+4.81}{3.80}{5.80} & \dci{+2.36}{2.04}{2.70} & \dci{+2.03}{1.55}{2.50} & \dci{-0.40}{-0.78}{-0.01} \\
Two heads, random negatives & \dci{+5.25}{4.30}{6.22} & \dci{+0.72}{0.51}{0.94} & \dci{+0.65}{0.29}{0.98} & \dci{-0.05}{-0.33}{0.23} \\
Two heads, image-matched negatives & \dci{+6.43}{5.43}{7.42} & \dci{+0.61}{0.36}{0.85} & \dci{+0.51}{0.14}{0.86} & \dci{-0.30}{-0.61}{0.01} \\
Two heads, report-only negatives & \dci{+4.69}{3.71}{5.67} & \dci{+0.59}{0.34}{0.83} & \dci{+0.53}{0.15}{0.89} & \dci{-0.09}{-0.37}{0.20} \\
Two heads, sex/age negatives & \dci{+1.98}{1.23}{2.73} & \dci{+0.64}{0.43}{0.85} & \dci{+0.54}{0.19}{0.86} & \dci{-0.12}{-0.39}{0.15} \\
\bottomrule
\end{tabular}
\end{table*}
\FloatBarrier

\section{Time-Conditioned Stream}
\label{sec:supp-stream}

\paragraph{Construction and training.}
For each image with a recorded acquisition time, the stream contains every available ECG of the same patient
within $\pm30$\,d. ECG supervision expands from 107{,}035 non-development training images with a
$\pm24$\,h snapshot to 168{,}790 with a stream. Concretely, each update uses the seed-fixed snapshot, when available,
and one ECG sampled uniformly from the stream. The sampled ECG may coincide with the snapshot. Both contribute
to marginal and conditional alignment at their own image-to-ECG offsets $\Delta t$, defined as ECG time minus image time.
Images without an ECG contribute to the image and report losses only. The stream therefore changes the
available supervision as well as the head parameterisation.

\paragraph{Negatives for stream ECGs.}
The snapshot and stream have separate neighbour tables. Each contains the 64 nearest report embeddings from
different patients of the same sex and within $\pm5$ years of age. We restrict both tables to patients with available ECG supervision.
For a stream positive, we draw 32 neighbours. For each negative, we choose the neighbour's ECG whose offset
from its own image is closest to the anchor's sampled offset. We use this ECG if the offsets differ by at most
24\,h. Otherwise we use that neighbour's snapshot ECG; if it has no snapshot, we use its nearest-offset ECG.
This keeps the report and demographic matching while aligning the temporal offsets where possible.

\paragraph{Heads and inference.}
The marginal, conditional and regression time-conditioned prediction heads use the unnormalised output
\begin{equation}
f(z,\Delta t)=t(z)+\exp\!\big(-|\Delta t|/\tau\big)s(z).
\end{equation}
For the two contrastive heads, $t$ and $s$ are separate linear output maps on a shared first layer and GELU.
For the regression head, they are linear maps on $z$. These maps form the time-invariant and exponentially decaying components. The exponentially decaying map starts at zero. Each head learns its own
$\tau=\max(e^\theta,0.1\,\mathrm{h})$, initialised at 24\,h, separately from its contrastive temperature.
At inference, $f(z,0)=t(z)+s(z)$ folds into a fixed head of the same shape as in \core w/o stream.
We use the conditional head for zero-shot identification, the marginal head for screening and retrieval,
and $z$ for probes. No ECG, report or time offset is needed.
\FloatBarrier

\section{Time Conditioning and Decay}
\label{sec:supp-stream-selection}

\paragraph{Design choice.}
The time-conditioned design was chosen on the development split, among alternative ways of using the longitudinal ECGs,
before its evaluation on the official validation split (\cref{sec:exp-val}); the test split has never been read.
Averaging the stream without time conditioning raised added information but lowered zero-shot identification relative
to \core w/o stream (\dci{-1.89}{-2.70}{-1.09}). Time conditioning kept the added-information gain and recovered
\dci{+2.84}{1.98}{3.71} identification points relative to stream averaging.

\paragraph{Learned versus fixed decay.}
The independently fitted fixed decay was 19.64\,h, estimated on a random half of non-development training
patients. On RAD-DINO, the learned decay values end between 22.0 and 25.7\,h. The contrastive heads move
toward the fitted timescale; the regression head moves away from it. Replacing learned decay with the fixed
value changes each evaluated metric by at most 0.02 points. The gain is therefore not evidence that learning
$\tau$ is necessary.
\FloatBarrier

\section{Temporal Targets and Branch Interpretation}
\label{sec:supp-trait}

\paragraph{Trait and state targets.}
The trait target is the time-weighted mean of the patient's other ECG measurements within $\pm30$\,d,
with weights $\exp(-|\Delta t|/(7\,\mathrm{d}))$ and the paired ECG excluded. The state target is the paired
measurement minus this trait. Probes predict each target beyond report, age and sex on 6{,}479 development
rows from 2{,}195 patients with another ECG. The analysis was designed for \core w/o stream and applied unchanged to \core.

\begin{table*}[!htbp]
\centering
\caption{\textbf{Shared Physiology and Paired-ECG Residuals.} Entries show mean added $R^2$ beyond report, age, and sex in points, with $95\%$ CIs. Contrasts compare \core with frozen and snapshot features.}
\label{tab:supp-trait-state}
\small
\setlength{\tabcolsep}{3pt}
\begin{tabular}{@{}lcccc@{}}
\toprule
& \multicolumn{2}{c}{RAD-DINO} & \multicolumn{2}{c}{CXR-MAE} \\
\cmidrule(lr){2-3}\cmidrule(l){4-5}
Arm & Trait & State & Trait & State \\
\midrule
Frozen & \vci{4.15}{3.38}{4.93} & \vci{0.03}{-0.05}{0.10} & \vci{4.19}{3.37}{5.06} & \vci{0.09}{0.01}{0.17} \\
Marginal-only & \vci{5.00}{4.15}{5.82} & \vci{0.05}{-0.03}{0.13} & \vci{5.19}{4.29}{6.14} & \vci{0.06}{-0.02}{0.14} \\
\core w/o stream & \vci{5.18}{4.33}{6.00} & \vci{0.06}{-0.02}{0.14} & \vci{5.32}{4.38}{6.28} & \vci{0.08}{-0.00}{0.16} \\
\oursrow \core & \vci{5.32}{4.47}{6.18} & \vci{0.04}{-0.04}{0.12} & \vci{5.40}{4.48}{6.35} & \vci{0.07}{-0.01}{0.15} \\
\midrule
\core $-$ frozen & \dci{+1.17}{0.76}{1.61} & \dci{+0.01}{-0.03}{0.06} & \dci{+1.21}{0.71}{1.68} & \dci{-0.02}{-0.08}{0.04} \\
\core $-$ \core w/o stream & \dci{+0.15}{0.04}{0.26} & \dci{-0.02}{-0.04}{-0.00} & \dci{+0.08}{-0.06}{0.23} & \dci{-0.01}{-0.04}{0.01} \\
\bottomrule
\end{tabular}
\end{table*}

Most added information concerns physiological traits shared across recordings (\cref{tab:supp-trait-state}). The \core $-$ frozen gain is larger
on the trait than the state by \dci{+1.15}{0.75}{1.61} on RAD-DINO and \dci{+1.23}{0.72}{1.71} on CXR-MAE.
The pattern persists when the trait uses ECGs at least 3\,d from the paired ECG. State residuals include
measurement noise, and averaging makes the trait a smoother target. These results do not establish that
transient physiology is absent from the image.

\paragraph{Limits of the branch interpretation.}
On RAD-DINO, the exponentially decaying component (nominal state branch) carries more trait information than the time-invariant component (nominal trait branch).
$t(z)-s(z)$ on the trait target is \dci{-0.33}{-0.56}{-0.10}. The ratio of state to trait branch norms
correlates negatively with measured ECG variability (\vci{-0.27}{-0.31}{-0.23}). In the regression head,
querying at the observed offset reduces cosine agreement relative to the zero-offset readout for ECGs
7 to 30\,d away (\dci{-2.10}{-2.35}{-1.83}). The decomposition supports training.
These results do not establish a biological separation of trait and state inside the heads.
\FloatBarrier

\section{Stream Gains and Costs}
\label{sec:supp-stream-cost}

\paragraph{Gains and costs.}
The final stream increments for both backbones are in \cref{tab:supp-attrib}. Identification, screening
AUROC and the 40k probe improve on both. The 12-finding AUROC falls on CXR-MAE
(\dci{-0.46}{-0.79}{-0.12}); RAD-DINO's change is \dci{-0.20}{-0.45}{0.06}. Under the downstream protocol,
Shenzhen TB falls on RAD-DINO by \dci{-0.35}{-0.56}{-0.14}. Heart segmentation also shows Dice losses.
With the convolutional decoder and 4{,}000 labels, RAD-DINO changes by \dci{-0.03}{-0.04}{-0.01}
relative to \core w/o stream (\cref{sec:supp-seg}).

\paragraph{Parameter cost.}
\core has 5{,}496{,}325 trainable parameters on either main backbone, compared with 4{,}446{,}210 for
\core w/o stream. The added 1{,}050{,}115 parameters are the exponentially decaying maps and three decay scalars.
The adapters still contain 1{,}033{,}728 parameters. Folding the heads at $\Delta t=0$ preserves their
inference shape and cost; tasks using $z$ discard the heads.
\FloatBarrier

\section{Paired-ECG Efficiency}
\label{sec:supp-scaling}

\begin{figure*}[!htbp]
\centering
\includegraphics[width=\textwidth]{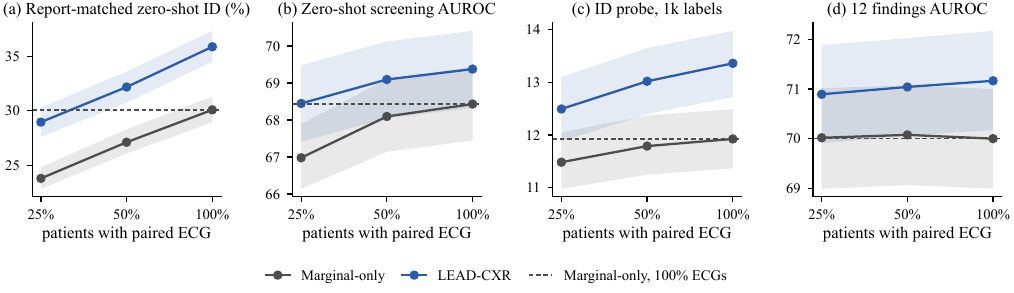}
\caption{\textbf{ECG Supervision Efficiency.} Curves compare scores in points across ECG-supervised patient fractions, keeping all images for image and report losses. Bands show $95\%$ CIs; the dashed line uses marginal-only with all paired ECGs.}
\label{fig:scaling}
\end{figure*}

At matched ECG fractions, \core improves identification over marginal-only by $+5.17$, $+5.07$
and $+5.80$ points at 25, 50 and 100\%, respectively (\cref{fig:scaling}).
With 50\% of the ECG-supervised patients, it improves over full-data marginal-only on identification
(\dci{+2.10}{1.10}{3.10}) and screening AUROC (\dci{+0.66}{0.32}{1.00}). Gains are also present for the 1k-label probe
(\dci{+1.10}{0.69}{1.47}), the 40k-label probe (\dci{+1.14}{0.53}{1.70}) and the 12 findings
(\dci{+1.04}{0.53}{1.53}). With 25\%, identification trails full-data marginal-only
(\dci{-1.13}{-2.19}{-0.11}). Screening (\dci{+0.02}{-0.40}{0.44}) and the 40k probe
(\dci{+0.47}{-0.08}{1.01}) have intervals spanning zero.

Against \core w/o stream at the same ECG fraction, identification rises by
\dci{+1.13}{0.61}{1.65} at 25\% and \dci{+0.97}{0.42}{1.49} at 50\%.
The 12-finding AUROC falls by \dci{-0.34}{-0.54}{-0.14} and
\dci{-0.28}{-0.50}{-0.06}, respectively.
\FloatBarrier

\section*{F. Clinical Transfer}

\section{Clinical Targets and Evaluation Scope}
\label{sec:supp-clinical-targets}

\paragraph{Sources and index time.}
Targets use MIMIC-IV 3.1 hospital records, MIMIC-CXR 2.0.0 metadata, and Symile-MIMIC 1.0.0 laboratory records.
For the EHR and event tasks, the index time $t$ is the CXR study date and time.
We exclude images lacking either field or a linked MIMIC-IV patient record.
Age is the patient's anchor age plus the difference between the imaging year and anchor year.
The definitions below describe label construction, not the scored cohort size.

\paragraph{Evaluation scope and prior development use.}
MIMIC downstream scoring uses official-validation patients, separately from development ECG analyses and the final ECG validation.
The EHR protocol previously used this split for development, so these scores are not untouched external validation.
Laboratory and event summaries use the \emph{FULL} model: report embeddings, age, sex, and image features.
Frozen-to-\core contrasts hold that context fixed and compare the added image representation; they are not CXR-only probe scores.

\paragraph{EHR cardiac labels.}
This group contains eight targets: four admission diagnoses, elevated NT-proBNP, and three mortality outcomes.
An admission contains $t$ when its admission and discharge times bracket the image.
We use the first matching admission.
All diagnosis positions are considered, and punctuation is removed from ICD codes before matching.
The admission diagnoses use ICD-9/ICD-10 prefixes: heart failure (428/I50), atrial fibrillation (42731/I48), myocardial infarction (410/I21 or I22), and cardiomyopathy (425/I42).
These labels and in-hospital death are undefined when no admission contains $t$.
In-hospital death uses the admission's hospital-expiration flag.

Elevated NT-proBNP uses the nearest nonmissing measurement of item 50963 within $\pm24$ hours.
The positive cutoff is strictly above $450$ pg/mL below age $50$, $900$ at ages $50$ through $75$, and $1{,}800$ above age $75$.
The label is undefined without a measurement in that window.
The remaining outcomes indicate recorded death within $30$ or $365$ days of $t$.
Patients with no recorded death are coded negative.
These two labels apply only the upper time bound.
They therefore differ from the event-task mortality definition below.
The aggregate EHR score does not establish a gain for every individual target.

\FloatBarrier

\section{Abnormal Laboratory Flags}
\label{sec:supp-lab-flags}
The eight flags use the laboratory values stored in each linked Symile-MIMIC record (\cref{tab:supp-lab-definitions}).
A missing measurement makes the corresponding target undefined.
The label-building code inherits laboratory-to-CXR timing from Symile-MIMIC rather than recomputing it.
We assume no additional timing window here.

\begin{table*}[!htbp]
\centering
\caption{\textbf{Abnormal Laboratory Flags.} Columns identify each MIMIC-IV measurement and its positive rule. Inequalities are strict and missing values are excluded per target.}
\label{tab:supp-lab-definitions}
\small
\setlength{\tabcolsep}{5pt}
\begin{tabular}{@{}llrl@{}}
\toprule
Target & Measurement & Item & Positive rule \\
\midrule
Hyperkalemia & Potassium & 50971 & $>5.0$ mEq/L \\
Hypokalemia & Potassium & 50971 & $<3.5$ mEq/L \\
Hyponatremia & Sodium & 50983 & $<135$ mEq/L \\
Hypocalcemia & Total calcium & 50893 & $<8.5$ mg/dL \\
Hypomagnesemia & Magnesium & 50960 & $<1.6$ mg/dL \\
Elevated creatinine & Creatinine & 50912 & $>1.2$ mg/dL \\
Anemia & Hemoglobin & 51222 & $<12$ g/dL (female), $<13$ g/dL (male) \\
Elevated lactate & Lactate & 50813 & $>2.0$ mmol/L \\
\bottomrule
\end{tabular}
\end{table*}

\FloatBarrier

\section{Continuous Laboratory Values}
\label{sec:supp-lab-values}
The separate regression task contains the $50$ measurements in \cref{tab:supp-continuous-labs}.
The label-building protocol transforms values as $\log(1+\max(v,0))$, except pH (50820) and base excess (50802), which remain untransformed.
Missing rows are excluded separately for each target.
The panel includes hematology, renal and metabolic measurements, blood gases, and sample-quality indices.
It is not a set of $50$ cardiac biomarkers.

\begin{table*}[!htbp]
\centering
\caption{\textbf{Continuous Laboratory Targets.} Columns pair MIMIC-IV item identifiers with measurements. Hemolysis, lipemia, and icterus are sample-quality indices.}
\label{tab:supp-continuous-labs}
\footnotesize
\setlength{\tabcolsep}{5pt}
\begin{tabular}{@{}rlrl@{}}
\toprule
Item & Measurement & Item & Measurement \\
\midrule
51221 & Hematocrit & 50934 & Hemolysis index \\
51265 & Platelet count & 51678 & Lipemia index \\
50912 & Creatinine & 50947 & Icterus index \\
50971 & Potassium & 50861 & Alanine aminotransferase \\
51222 & Hemoglobin & 50878 & Aspartate aminotransferase \\
51301 & White blood cells & 50813 & Lactate \\
51249 & Mean corpuscular hemoglobin concentration & 50863 & Alkaline phosphatase \\
51279 & Red blood cells & 50885 & Total bilirubin \\
51250 & Mean corpuscular volume & 50820 & pH \\
51248 & Mean corpuscular hemoglobin & 50862 & Albumin \\
51277 & Red cell distribution width & 50802 & Base excess \\
51006 & Urea nitrogen & 50821 & Oxygen partial pressure \\
50983 & Sodium & 50804 & Calculated total carbon dioxide \\
50902 & Chloride & 50818 & Carbon dioxide partial pressure \\
50882 & Bicarbonate & 52075 & Absolute neutrophil count \\
50868 & Anion gap & 52073 & Absolute eosinophil count \\
50931 & Glucose & 52074 & Absolute monocyte count \\
50960 & Magnesium & 52069 & Absolute basophil count \\
50893 & Total calcium & 51133 & Absolute lymphocyte count \\
50970 & Phosphate & 50910 & Creatine kinase \\
51237 & International normalized ratio & 52135 & Immature granulocytes \\
51274 & Prothrombin time & 51146 & Basophils \\
51275 & Partial thromboplastin time & 51256 & Neutrophils \\
51254 & Monocytes & 51200 & Eosinophils \\
51244 & Lymphocytes & 52172 & Red cell distribution width, SD \\
\bottomrule
\end{tabular}
\end{table*}

\FloatBarrier

\section{One-Year Clinical Events}
\label{sec:supp-events}
The four outcomes describe events recorded after imaging, within $365$ days.
For admission-based outcomes, the future admission must begin in $(t,t+365\,\mathrm{d}]$.
A qualifying diagnosis on any admission beginning at or before $t$, including the admission containing the image, excludes that image from the corresponding target.
The targets are defined as follows.
\textbf{New atrial fibrillation or flutter.}
This target requires a future admission carrying ICD-10 prefix I48 or ICD-9 code 42731 or 42732.
Unlike the EHR admission label, this definition explicitly includes the ICD-9 atrial-flutter code.
\textbf{Heart-failure admission.}
This target requires a future admission carrying ICD-10 prefix I50 or codes I110, I130, I132.
ICD-9 prefix 428 or codes 40201, 40211, 40291, 40401, 40403, 40411, 40413, 40491, 40493 also qualify.
The additional hypertensive-heart-disease codes make this definition broader than the EHR admission label.
\textbf{Pacemaker or defibrillator implantation.}
This target requires a generator-insertion procedure dated after the imaging date and within $365$ days.
The procedure must match ICD-10-PCS \texttt{\detokenize{^0JH[68][03][4-9]}} or ICD-9 codes 3780 through 3783 or 3794 through 3796.
A qualifying procedure on or before the imaging date excludes the image.
\textbf{One-year death.}
This target requires a recorded death date after the imaging date and within $365$ days.
Death on or before the imaging date excludes the image; no recorded death is coded negative.
Negative event labels mean no qualifying event was recorded in MIMIC-IV.
Care outside the hospital system is not observed, and recorded out-of-hospital mortality extends up to one year after the last discharge.
These labels therefore describe recorded-event prediction, rather than complete ascertainment of every patient's one-year outcome.

\paragraph{Group overlap.}
One-year mortality appears in both the EHR and event groups, but the eligibility and timestamp rules differ.
The eight downstream groups are evaluation groupings rather than disjoint sets of outcomes.

\FloatBarrier

\section{Downstream Gains Over Frozen Features}
\label{sec:supp-down}

We compare \core with the same frozen backbone under task-specific probe protocols (\cref{tab:supp-down-frozen}).
Laboratory and event probes include report embeddings, age, and sex; \cref{sec:supp-clinical-targets} defines their scope.
Downstream scoring uses official validation, with prior development use disclosed for EHR labels; this is separate from the official ECG validation.
CIs are above zero for 14 of 16 downstream comparisons; both EHR cardiac contrasts include zero.
Paired contrasts pool three RAD-DINO or two CXR-MAE seeds.
CheXchoNet predicts severe LVH or dilated LV.
\begin{table}[!htbp]
\centering
\caption{\textbf{Clinical Gains Over Frozen Features.} Entries show paired AUROC or laboratory $R^2$ differences ($\times100$), with $95\%$ patient-cluster CIs. The lower block varies the CheXchoNet training-patient fraction.}
\label{tab:supp-down-frozen}
\small
\setlength{\tabcolsep}{3pt}
\begin{tabular}{@{}lcc@{}}
\toprule
Task & RAD-DINO & CXR-MAE \\
\midrule
12 findings & \dci{+2.43}{1.20}{3.72} & \dci{+5.64}{4.04}{7.10} \\
9 acute tasks & \dci{+1.42}{0.67}{2.05} & \dci{+2.36}{1.66}{3.13} \\
8 EHR cardiac labels & \dci{+0.11}{-0.58}{1.48} & \dci{+2.16}{-0.16}{4.01} \\
8 lab flags & \dci{+1.23}{0.99}{1.45} & \dci{+1.32}{1.04}{1.61} \\
50 lab values & \dci{+1.37}{1.26}{1.50} & \dci{+1.48}{1.33}{1.64} \\
4 one-year events & \dci{+0.89}{0.56}{1.20} & \dci{+1.24}{0.77}{1.68} \\
Shenzhen TB & \dci{+1.04}{0.31}{1.77} & \dci{+1.08}{0.15}{2.00} \\
VinDr-CXR & \dci{+1.25}{0.75}{1.84} & \dci{+1.30}{0.81}{1.80} \\
\midrule
\multicolumn{3}{@{}l}{\emph{CheXchoNet: share of training patients}} \\
1\% & \dci{+2.92}{2.49}{3.35} & \dci{+3.15}{2.59}{3.70} \\
5\% & \dci{+1.65}{1.18}{2.14} & \dci{+1.13}{0.71}{1.56} \\
10\% & \dci{+1.38}{0.93}{1.85} & \dci{+0.69}{0.29}{1.09} \\
25\% & \dci{+1.24}{0.83}{1.64} & \dci{+0.57}{0.17}{0.96} \\
100\% & \dci{+1.01}{0.61}{1.40} & \dci{+0.43}{0.03}{0.85} \\
\bottomrule
\end{tabular}
\end{table}
\FloatBarrier

\section{Full Downstream Scores}
\label{sec:supp-down-scores}

\Cref{tab:supp-down-abs} gives absolute seed means for \cref{tab:down} and the component arms.
Paired contrasts with CIs are in \cref{tab:supp-down-frozen,tab:supp-down}.
\begin{table*}[!htbp]
\centering
\caption{\textbf{Downstream Transfer.} Task-specific AUROC or laboratory $R^2$ scores are scaled by $100$; laboratory and event probes include report and demographic context. Bold marks the largest estimate within each backbone.}
\label{tab:supp-down-abs}
\footnotesize
\setlength{\tabcolsep}{3pt}
\begin{tabular}{@{}lcccccccc@{}}
\toprule
Encoder & 12 findings & Acute (9) & EHR cardiac (8) & Lab flags (8) & Lab values (50) & Events (4) & Shenzhen TB & VinDr-CXR \\
\midrule
\multicolumn{9}{@{}l}{\emph{RAD-DINO}} \\
Frozen & 78.27 & 78.42 & 81.56 & 64.21 & 7.18 & 81.03 & 96.31 & 93.64 \\
Marginal-only & 79.23 & 78.88 & \best{81.77} & 64.85 & 7.92 & 81.54 & 96.59 & 94.01 \\
\core w/o stream & 80.44 & 79.56 & \best{81.77} & 65.15 & 8.25 & 81.77 & \best{97.69} & \best{94.99} \\
\oursrow \core & \best{80.70} & \best{79.84} & 81.67 & \best{65.44} & \best{8.56} & \best{81.92} & 97.34 & 94.89 \\
\midrule
\multicolumn{9}{@{}l}{\emph{CXR-MAE}} \\
Frozen & 72.69 & 77.75 & 78.03 & 64.44 & 7.80 & 81.07 & 95.43 & 92.89 \\
Marginal-only & 75.86 & 78.89 & 78.83 & 65.41 & 8.89 & 81.97 & 95.85 & 93.13 \\
\core w/o stream & \best{78.60} & 80.04 & 80.10 & 65.58 & 9.12 & 82.23 & \best{96.50} & \best{94.26} \\
\oursrow \core & 78.32 & \best{80.11} & \best{80.19} & \best{65.76} & \best{9.28} & \best{82.31} & \best{96.50} & 94.19 \\
\bottomrule
\end{tabular}
\end{table*}
\FloatBarrier

\section{CheXchoNet Label Efficiency}
\label{sec:supp-chex}

\Cref{tab:chexchonet,tab:supp-chex-abs} report seed-mean AUROC by fraction of training patients.
The 1\% setting is the primary label-scarce comparison.
Gains over frozen features are largest at the smallest label fraction.
At 1\%, stream increments are \dci{+0.05}{-0.06}{0.15} on RAD-DINO and \dci{+0.09}{-0.03}{0.22} on CXR-MAE; neither interval excludes zero.
\begin{table}[!htbp]
\centering
\caption{\textbf{Few-Label CheXchoNet.} AUROC ($\times100$) compares frozen and \core features by training-patient fraction. Bold marks the larger estimate within each backbone; parentheses give gains over frozen.}
\label{tab:chexchonet}
\small
\setlength{\tabcolsep}{3pt}
\begin{tabular}{@{}lcccc@{}}
\toprule
& \multicolumn{2}{c}{RAD-DINO} & \multicolumn{2}{c}{CXR-MAE} \\
\cmidrule(lr){2-3}\cmidrule(l){4-5}
Labels & Frozen & \core & Frozen & \core \\
\midrule
1\%   & 62.70 & \best{65.62}\gain{2.92} & 63.94 & \best{67.08}\gain{3.14} \\
5\%   & 66.75 & \best{68.40}\gain{1.65} & 70.19 & \best{71.32}\gain{1.13} \\
10\%  & 68.53 & \best{69.91}\gain{1.38} & 72.27 & \best{72.96}\gain{0.69} \\
25\%  & 72.04 & \best{73.29}\gain{1.25} & 74.35 & \best{74.92}\gain{0.57} \\
100\% & 76.02 & \best{77.02}\gain{1.00} & 77.47 & \best{77.91}\gain{0.44} \\
\bottomrule
\end{tabular}
\end{table}
\begin{table*}[!htbp]
\centering
\caption{\textbf{CheXchoNet With Confidence Intervals.} Composite-label AUROC ($\times100$) is shown by training-patient fraction, with $95\%$ patient-cluster CIs. Rows compare frozen features and component arms.}
\label{tab:supp-chex-abs}
\small
\setlength{\tabcolsep}{3pt}
\begin{tabular}{@{}lccccc@{}}
\toprule
Encoder & 1\% & 5\% & 10\% & 25\% & 100\% \\
\midrule
\multicolumn{6}{@{}l}{\emph{RAD-DINO}} \\
Frozen & \vci{62.70}{61.76}{63.61} & \vci{66.75}{65.65}{67.77} & \vci{68.53}{67.39}{69.64} & \vci{72.04}{70.91}{73.13} & \vci{76.02}{74.80}{77.17} \\
Marginal-only & \vci{64.97}{63.99}{65.86} & \vci{67.98}{66.84}{69.04} & \vci{69.54}{68.37}{70.65} & \vci{72.83}{71.67}{73.94} & \vci{76.72}{75.48}{77.89} \\
\core w/o stream & \vci{65.57}{64.58}{66.52} & \vci{68.38}{67.22}{69.43} & \vci{69.86}{68.69}{70.98} & \vci{73.21}{72.07}{74.35} & \vci{76.91}{75.70}{78.06} \\
\oursrow \core & \vci{65.62}{64.67}{66.54} & \vci{68.40}{67.23}{69.46} & \vci{69.91}{68.73}{71.07} & \vci{73.29}{72.13}{74.43} & \vci{77.02}{75.81}{78.16} \\
\midrule
\multicolumn{6}{@{}l}{\emph{CXR-MAE}} \\
Frozen & \vci{63.94}{62.97}{64.83} & \vci{70.19}{69.11}{71.24} & \vci{72.27}{71.15}{73.36} & \vci{74.35}{73.21}{75.46} & \vci{77.47}{76.30}{78.64} \\
Marginal-only & \vci{66.27}{65.21}{67.22} & \vci{71.00}{69.92}{72.09} & \vci{72.80}{71.65}{73.95} & \vci{74.84}{73.70}{75.94} & \vci{77.84}{76.67}{78.97} \\
\core w/o stream & \vci{66.99}{65.93}{67.94} & \vci{71.21}{70.13}{72.26} & \vci{72.81}{71.64}{73.93} & \vci{74.78}{73.64}{75.87} & \vci{77.65}{76.45}{78.79} \\
\oursrow \core & \vci{67.08}{66.03}{68.04} & \vci{71.32}{70.24}{72.40} & \vci{72.96}{71.80}{74.08} & \vci{74.92}{73.78}{76.00} & \vci{77.91}{76.69}{79.05} \\
\bottomrule
\end{tabular}
\end{table*}
\FloatBarrier

\section{Downstream Component Contrasts}
\label{sec:supp-down-components}

\Cref{tab:supp-down} compares \core with marginal-only and \core w/o stream.
The first contrast adds report and conditional losses plus the stream; the second adds stream coverage and time conditioning.
The stream improves RAD-DINO laboratory and event prediction but lowers Shenzhen TB AUROC by \dci{-0.35}{-0.56}{-0.14}.
\begin{table*}[!htbp]
\centering
\caption{\textbf{Downstream Component Contrasts.} Entries show \core minus each reference in AUROC or laboratory $R^2$ points ($\times100$), with paired $95\%$ CIs. The snapshot comparison adds stream coverage and time conditioning.}
\label{tab:supp-down}
\footnotesize
\setlength{\tabcolsep}{3pt}
\begin{tabular}{@{}lcccc@{}}
\toprule
& \multicolumn{2}{c}{RAD-DINO} & \multicolumn{2}{c}{CXR-MAE} \\
\cmidrule(lr){2-3}\cmidrule(l){4-5}
Task & vs.\ marginal-only & vs.\ \core w/o stream & vs.\ marginal-only & vs.\ \core w/o stream \\
\midrule
12 findings & \dci{+1.47}{0.55}{2.41} & \dci{+0.26}{-0.18}{0.76} & \dci{+2.46}{1.25}{3.57} & \dci{-0.28}{-0.81}{0.19} \\
9 acute tasks & \dci{+0.96}{0.61}{1.29} & \dci{+0.28}{0.10}{0.43} & \dci{+1.22}{0.69}{1.68} & \dci{+0.07}{-0.21}{0.30} \\
8 EHR cardiac labels & \dci{-0.10}{-0.62}{0.71} & \dci{-0.10}{-0.35}{0.13} & \dci{+1.36}{0.76}{2.46} & \dci{+0.09}{-0.25}{0.47} \\
8 lab flags & \dci{+0.59}{0.43}{0.74} & \dci{+0.30}{0.21}{0.38} & \dci{+0.35}{0.19}{0.50} & \dci{+0.18}{0.09}{0.27} \\
50 lab values & \dci{+0.64}{0.56}{0.72} & \dci{+0.31}{0.26}{0.35} & \dci{+0.40}{0.31}{0.49} & \dci{+0.16}{0.11}{0.20} \\
4 one-year events & \dci{+0.38}{0.20}{0.54} & \dci{+0.14}{0.06}{0.22} & \dci{+0.35}{0.12}{0.55} & \dci{+0.08}{-0.06}{0.22} \\
Shenzhen TB & \dci{+0.76}{0.22}{1.32} & \dci{-0.35}{-0.56}{-0.14} & \dci{+0.65}{0.03}{1.29} & \dci{-0.00}{-0.22}{0.21} \\
VinDr-CXR & \dci{+0.88}{0.52}{1.29} & \dci{-0.10}{-0.23}{0.03} & \dci{+1.06}{0.69}{1.46} & \dci{-0.07}{-0.22}{0.06} \\
\midrule
\multicolumn{5}{@{}l}{\emph{CheXchoNet: share of training patients}} \\
1\% & \dci{+0.65}{0.37}{0.90} & \dci{+0.05}{-0.06}{0.15} & \dci{+0.81}{0.53}{1.11} & \dci{+0.09}{-0.03}{0.22} \\
5\% & \dci{+0.43}{0.12}{0.75} & \dci{+0.02}{-0.12}{0.16} & \dci{+0.32}{0.03}{0.59} & \dci{+0.11}{-0.03}{0.26} \\
10\% & \dci{+0.38}{0.06}{0.68} & \dci{+0.06}{-0.10}{0.20} & \dci{+0.15}{-0.11}{0.41} & \dci{+0.15}{0.01}{0.28} \\
25\% & \dci{+0.46}{0.18}{0.72} & \dci{+0.08}{-0.05}{0.20} & \dci{+0.08}{-0.18}{0.34} & \dci{+0.14}{0.01}{0.27} \\
100\% & \dci{+0.31}{0.04}{0.59} & \dci{+0.11}{-0.02}{0.24} & \dci{+0.06}{-0.21}{0.35} & \dci{+0.25}{0.12}{0.39} \\
\bottomrule
\end{tabular}
\end{table*}
\FloatBarrier

\section{Published Physiological-Distillation Protocol}
\label{sec:supp-published}

We reproduce PaCX-MAE~\cite{liu2026pacx} using the same starting backbone and its published linear-probe code (\cref{tab:pacxbench,tab:supp-pacxbench}).
These seed-mean results use a different protocol from \cref{tab:supp-down-abs,tab:supp-chex-abs}; absolute scores should not be compared across protocols.
Relative to \core w/o stream, CXR-MAE loses Shenzhen TB AUROC (\dci{-0.61}{-1.22}{-0.03}) and VinDr-CXR AUROC (\dci{-0.40}{-0.53}{-0.29}).
\begin{table}[!htbp]
\centering
\caption{\textbf{PaCX-MAE Benchmark.} AUROC ($\times100$) compares frozen, reproduced PaCX-MAE, and \core features under the published probe protocol. Bold marks the largest estimate per backbone; parentheses give gains over frozen.}
\label{tab:pacxbench}
\small
\setlength{\tabcolsep}{3pt}
\begin{tabular}{@{}lccc@{}}
\toprule
Task & Frozen & PaCX-MAE & \core \\
\midrule
\multicolumn{4}{@{}l}{\emph{RAD-DINO}} \\
Shenzhen   & 94.73 & 93.78 & \best{95.26}\gain{0.53} \\
CheXchoNet & 79.44 & 80.24 & \best{80.57}\gain{1.13} \\
VinDr      & 90.47 & 91.03 & \best{92.04}\gain{1.57} \\
NIH-14     & 78.65 & 79.94 & \best{81.17}\gain{2.52} \\
\midrule
\multicolumn{4}{@{}l}{\emph{CXR-MAE}} \\
Shenzhen   & 87.85 & 88.28 & \best{89.22}\gain{1.37} \\
CheXchoNet & 79.32 & 80.11 & \best{80.22}\gain{0.90} \\
VinDr      & 84.37 & 87.12 & \best{89.40}\gain{5.03} \\
NIH-14     & 77.91 & 78.74 & \best{79.89}\gain{1.98} \\
\bottomrule
\end{tabular}
\end{table}
\begin{table*}[!htbp]
\centering
\caption{\textbf{Published-Protocol Benchmark With Intervals.} AUROC ($\times100$) compares frozen, reproduced PaCX-MAE, and \core features. Brackets show $95\%$ paired patient-cluster CIs.}
\label{tab:supp-pacxbench}
\small
\setlength{\tabcolsep}{3pt}
\begin{tabular}{@{}lcccc@{}}
\toprule
Encoder or contrast & Shenzhen TB & CheXchoNet & VinDr-CXR & NIH-14 \\
\midrule
\multicolumn{5}{@{}l}{\emph{RAD-DINO}} \\
Frozen & \vci{94.73}{91.09}{97.55} & \vci{79.44}{78.15}{80.77} & \vci{90.47}{89.77}{91.14} & \vci{78.65}{77.93}{79.29} \\
PaCX-MAE & \vci{93.78}{89.37}{97.22} & \vci{80.24}{78.94}{81.57} & \vci{91.03}{90.34}{91.68} & \vci{79.94}{79.20}{80.57} \\
\oursrow \core & \vci{95.26}{91.76}{97.93} & \vci{80.57}{79.31}{81.91} & \vci{92.04}{91.44}{92.62} & \vci{81.17}{80.52}{81.75} \\
\core $-$ frozen & \dci{+0.53}{-1.14}{2.34} & \dci{+1.13}{0.62}{1.65} & \dci{+1.57}{1.24}{1.91} & \dci{+2.52}{2.19}{2.87} \\
\core $-$ PaCX-MAE & \dci{+1.48}{0.14}{3.04} & \dci{+0.33}{0.01}{0.66} & \dci{+1.01}{0.79}{1.25} & \dci{+1.23}{1.02}{1.44} \\
\midrule
\multicolumn{5}{@{}l}{\emph{CXR-MAE}} \\
Frozen & \vci{87.85}{81.63}{93.30} & \vci{79.32}{77.76}{80.82} & \vci{84.37}{83.14}{85.61} & \vci{77.91}{77.14}{78.62} \\
PaCX-MAE & \vci{88.28}{82.20}{93.49} & \vci{80.11}{78.56}{81.58} & \vci{87.12}{86.12}{88.07} & \vci{78.74}{77.96}{79.44} \\
\oursrow \core & \vci{89.22}{83.38}{94.19} & \vci{80.22}{78.70}{81.69} & \vci{89.40}{88.56}{90.18} & \vci{79.89}{79.15}{80.56} \\
\core $-$ frozen & \dci{+1.37}{-0.45}{3.40} & \dci{+0.90}{0.34}{1.47} & \dci{+5.03}{4.21}{5.90} & \dci{+1.98}{1.69}{2.29} \\
\core $-$ PaCX-MAE & \dci{+0.94}{-0.27}{2.30} & \dci{+0.11}{-0.18}{0.41} & \dci{+2.27}{1.83}{2.76} & \dci{+1.15}{1.00}{1.31} \\
\bottomrule
\end{tabular}
\end{table*}
\FloatBarrier

\section{Few-Label Heart Segmentation}
\label{sec:supp-seg}

We freeze the encoder and train a small convolutional decoder on 5 to 4{,}000 labelled images.

\begin{figure*}[!htbp]
\centering
\includegraphics[width=\textwidth]{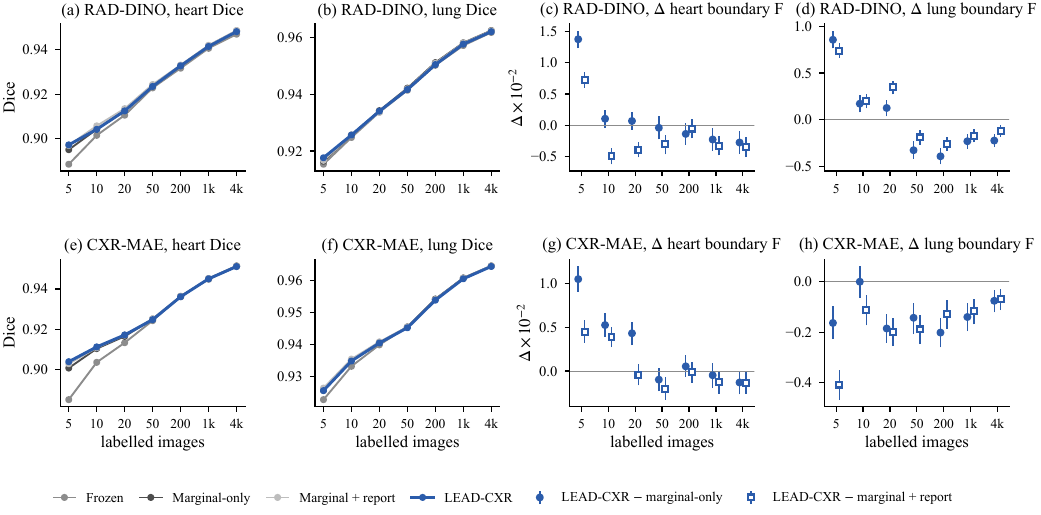}
\caption{\textbf{Few-Label Segmentation.} Panels compare heart and lung Dice across frozen features and component arms. Dice is unscaled; boundary F differences at $2$ pixels are percentage points for \core minus marginal-only (filled) and minus marginal $+$ report (open), with $95\%$ CIs.}
\label{fig:supp-seg}
\end{figure*}

At 5 labelled images, \core improves heart Dice over frozen by \dci{+0.87}{0.79}{0.95} points
on RAD-DINO and \dci{+1.88}{1.77}{2.00} on CXR-MAE (\cref{fig:supp-seg}).
Relative to marginal-only, the corresponding gains are \dci{+0.22}{0.19}{0.25} and
\dci{+0.31}{0.28}{0.35}. Cardiothoracic-ratio absolute error changes by $-0.18$ and $-1.45$ points.
At 50 or more labels, the Dice differences from marginal-only are smaller than 0.1 points.
Several intervals lie below zero: with 4{,}000 labels, the differences are
\dci{-0.04}{-0.06}{-0.01} on RAD-DINO and \dci{-0.03}{-0.05}{-0.02} on CXR-MAE.

The stream also has segmentation costs relative to \core w/o stream. On RAD-DINO, it lowers heart Dice
at every evaluated size from 10 to 4{,}000 labels. The changes include \dci{-0.08}{-0.09}{-0.06} at 10
and \dci{-0.03}{-0.04}{-0.01} at 4{,}000. On CXR-MAE, it improves Dice at 5 to 20 labels but lowers it
at 200 and 4{,}000, both \dci{-0.01}{-0.02}{-0.00}. Gains on physiological readouts therefore do not
imply segmentation gains at every label budget.
\FloatBarrier

\section{Report Generation, Diff-VQA, and Detection}
\label{sec:supp-gen}

We train the fixed report-generation, Diff-VQA and VinDr box-detection heads on backbone features
from \core, marginal-only and \core w/o stream (\cref{tab:supp-gen}). Each RAD-DINO arm has three encoder states and
three head seeds. For each head seed, we average across encoder states and compute the paired
arm difference. The 95\% interval is $t$-based with two degrees of freedom.
Report generation and Diff-VQA use MIMIC-CXR validation studies; detection uses VinDr validation.
These fixed downstream protocols are separate from the official ECG validation (\cref{sec:exp-val}).

\begin{table*}[!htbp]
\centering
\caption{\textbf{Language and Detection Heads.} Entries show \core minus each reference in points ($\times100$), with $95\%$ $t$-intervals. Seen-answer similarity uses answers occurring verbatim in training.}
\label{tab:supp-gen}
\small
\setlength{\tabcolsep}{3pt}
\begin{tabular}{@{}lcc@{}}
\toprule
Metric & Marginal-only & \core w/o stream \\
\midrule
Report token F1 & \dci{+1.43}{-0.52}{3.38} & \dci{+0.71}{-0.50}{1.93} \\
Diff-VQA token F1 & \dci{+0.53}{-0.81}{1.87} & \dci{+0.43}{-0.53}{1.38} \\
VinDr macro AP & \dci{+0.02}{-0.28}{0.33} & \dci{-0.04}{-0.78}{0.71} \\
Diff-VQA seen-answer edit similarity & \dci{+0.51}{0.09}{0.92} & \dci{+0.25}{-0.38}{0.89} \\
Diff-VQA exact match & \dci{+0.30}{-0.43}{1.03} & \dci{-0.18}{-0.24}{-0.12} \\
\bottomrule
\end{tabular}
\end{table*}

Relative to marginal-only, 46 of the 47 defined metrics have intervals containing zero.
The one positive interval is Diff-VQA edit similarity on answers seen verbatim in training.
Relative to \core w/o stream, overall Diff-VQA exact match falls by
\dci{-0.18}{-0.24}{-0.12}. The seen-report fallback stratum is empty, so its metrics are undefined. These results do not establish a general gain
for language generation or box detection.
\FloatBarrier

\section*{G. Generality}

\section{Additional Backbone Comparisons}
\label{sec:supp-extra-comparisons}

\begin{figure*}[!htbp]
\centering
\includegraphics[width=\textwidth]{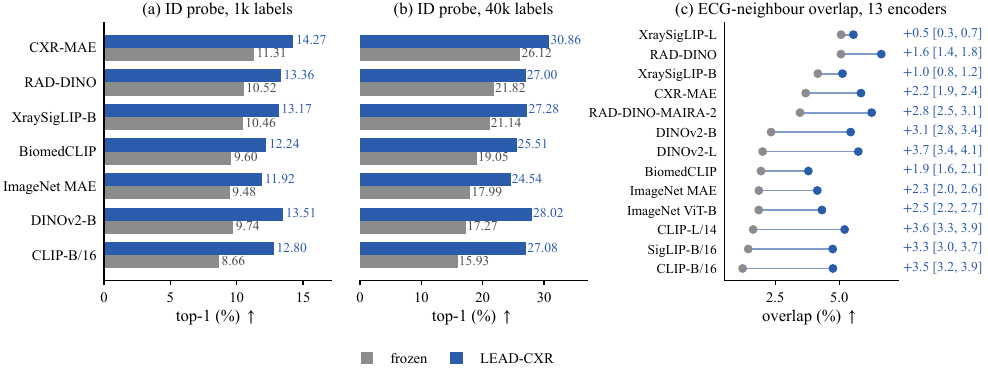}
\caption{\textbf{Transfer Across Backbones.} Panels compare frozen and \core features using identification accuracy and image/ECG-residual neighbour overlap (both \%). Annotations give paired differences with $95\%$ CIs.}
\label{fig:backbones}
\end{figure*}

\Cref{fig:backbones} evaluates development patients on seven backbones with repeated-seed identification probes and 13 with first-seed neighbourhood overlap.
RAD-DINO uses three training seeds and each other backbone two.
Probe budgets are 1k and 40k labels; overlap uses mutual 10-nearest-neighbour sets.
Identification improves at both budgets on all seven backbones, and overlap increases on all 13.
The frozen survey and these two studies cover different encoder sets.
\FloatBarrier

\section{Teacher, Report, and Backbone Swaps}
\label{sec:exp-robust}

\begin{table}[t]
\centering
\caption{\textbf{Transfer across ECG teachers.}
Marginal-only and \core use each named teacher on RAD-DINO; identification accuracy and screening AUROC are $\times100$.
Bold marks larger estimates; arrows show paired gains, green when the $95\%$ CI is above zero.}
\label{tab:teacher-main}
\footnotesize
\setlength{\tabcolsep}{2pt}
\begin{tabular}{@{}lc>{\columncolor{leadfill}}cc>{\columncolor{leadfill}}c@{}}
\toprule
& \multicolumn{2}{c}{Matched identification} & \multicolumn{2}{c}{Screening AUROC} \\
\cmidrule(lr){2-3}\cmidrule(l){4-5}
ECG teacher & Marginal & \core & Marginal & \core \\
\midrule
ECGFounder~\cite{ecgfounder} & 30.09 & \textbf{35.88}\gain{5.80} & 68.43 & \textbf{69.38}\gain{0.95} \\
ECG-FM~\cite{ecgfm} & 13.49 & \textbf{16.13}\gain{2.63} & 64.61 & \textbf{66.03}\gain{1.42} \\
HuBERT-ECG~\cite{hubertecg} & 22.40 & \textbf{27.16}\gain{4.77} & 66.93 & \textbf{68.88}\gain{1.95} \\
MERL~\cite{merl} & 24.37 & \textbf{30.25}\gain{5.88} & 65.32 & \textbf{66.94}\gain{1.62} \\
ST-MEM~\cite{stmem} & 29.86 & \textbf{35.50}\gain{5.64} & 62.44 & \textbf{64.86}\gain{2.43} \\
ECG-JEPA~\cite{ecgjepa} & 27.40 & \textbf{32.63}\gain{5.22} & 64.39 & \textbf{66.33}\gain{1.94} \\
\bottomrule
\end{tabular}
\end{table}

\Cref{tab:teacher-main} compares marginal-only and \core under each ECG teacher, and \cref{tab:supp-bb} adds report-encoder and backbone swaps.
The upper blocks use RAD-DINO and three seeds, with the original ECGFounder and CXR-BERT pair first.
Additional vision backbones use two seeds each with that teacher and report encoder.
\begin{table*}[!htbp]
\centering
\caption{\textbf{Teacher, Report, and Backbone Swaps.} Entries show \core minus marginal-only in points, with $95\%$ CIs. Teacher swaps change both arms; report-encoder swaps change only \core.}
\label{tab:supp-bb}
\small
\setlength{\tabcolsep}{3pt}
\renewcommand{\dci}[3]{\shortstack{$#1$\\{\scriptsize[$#2$,\,$#3$]}}}
\begin{tabular}{@{}llcccccc@{}}
\toprule
ECG teacher & Report text & Report-matched ID & Screening & Report-negative & Retrieval & 40k probe & 12 findings \\
\midrule
ECGFounder & CXR-BERT & \dci{+5.80}{4.74}{6.83} & \dci{+0.95}{0.67}{1.22} & \dci{+0.94}{0.49}{1.37} & \dci{+0.63}{0.11}{1.17} & \dci{+2.20}{1.56}{2.86} & \dci{+1.17}{0.61}{1.68} \\
\midrule
ECG-FM & CXR-BERT & \dci{+2.63}{1.71}{3.50} & \dci{+1.42}{1.14}{1.71} & \dci{+1.50}{1.11}{1.90} & \dci{+2.13}{1.26}{2.97} & \dci{+0.86}{0.37}{1.35} & \dci{+1.54}{1.04}{2.02} \\
HuBERT-ECG & CXR-BERT & \dci{+4.77}{3.81}{5.71} & \dci{+1.95}{1.66}{2.23} & \dci{+1.97}{1.59}{2.33} & \dci{+0.16}{-0.35}{0.71} & \dci{+1.42}{0.84}{1.99} & \dci{+1.13}{0.63}{1.59} \\
MERL & CXR-BERT & \dci{+5.88}{4.90}{6.92} & \dci{+1.62}{1.31}{1.92} & \dci{+1.60}{1.16}{2.01} & \dci{+0.50}{-0.03}{1.02} & \dci{+2.50}{1.89}{3.08} & \dci{+1.07}{0.50}{1.59} \\
ST-MEM & CXR-BERT & \dci{+5.64}{4.63}{6.69} & \dci{+2.43}{2.08}{2.77} & \dci{+2.30}{1.85}{2.73} & \dci{+0.63}{0.12}{1.17} & \dci{+2.53}{1.86}{3.17} & \dci{+0.96}{0.37}{1.53} \\
ECG-JEPA & CXR-BERT & \dci{+5.22}{4.25}{6.27} & \dci{+1.94}{1.63}{2.27} & \dci{+2.18}{1.74}{2.62} & \dci{+0.52}{-0.03}{1.06} & \dci{+1.51}{0.87}{2.14} & \dci{+1.22}{0.68}{1.73} \\
\midrule
ECGFounder & MiniLM & \dci{+5.97}{4.90}{7.03} & \dci{+1.19}{0.91}{1.45} & \dci{+1.09}{0.65}{1.51} & \dci{+0.54}{0.01}{1.05} & \dci{+1.77}{1.14}{2.39} & \dci{-0.07}{-0.55}{0.36} \\
ECGFounder & RadBERT & \dci{+6.19}{5.13}{7.17} & \dci{+1.01}{0.75}{1.27} & \dci{+0.93}{0.51}{1.34} & \dci{+0.53}{0.01}{1.06} & \dci{+1.87}{1.20}{2.48} & \dci{-0.12}{-0.60}{0.32} \\
ECGFounder & MedCPT & \dci{+6.02}{4.94}{7.05} & \dci{+1.02}{0.76}{1.28} & \dci{+0.93}{0.51}{1.35} & \dci{+0.50}{-0.02}{1.02} & \dci{+1.70}{1.07}{2.34} & \dci{-0.10}{-0.59}{0.32} \\
ECGFounder & BiomedCLIP text & \dci{+5.69}{4.64}{6.75} & \dci{+1.02}{0.75}{1.28} & \dci{+0.92}{0.50}{1.34} & \dci{+0.72}{0.18}{1.26} & \dci{+1.84}{1.21}{2.48} & \dci{-0.09}{-0.58}{0.34} \\
\midrule
\multicolumn{2}{@{}l}{Backbone: ImageNet MAE} & \dci{+3.73}{2.62}{4.75} & \dci{+0.79}{0.36}{1.21} & \dci{+0.49}{-0.07}{1.07} & \dci{+0.63}{-0.10}{1.36} & \dci{+1.67}{1.00}{2.36} & \dci{+2.44}{1.68}{3.20} \\
\multicolumn{2}{@{}l}{Backbone: DINOv2-B} & \dci{+3.01}{2.00}{4.10} & \dci{+0.56}{0.12}{1.03} & \dci{+0.51}{-0.05}{1.12} & \dci{+1.44}{0.83}{2.09} & \dci{+0.55}{-0.13}{1.20} & \dci{+1.62}{0.98}{2.26} \\
\multicolumn{2}{@{}l}{Backbone: CLIP-B/16} & \dci{+4.86}{3.77}{5.92} & \dci{+1.71}{1.23}{2.13} & \dci{+1.37}{0.80}{1.93} & \dci{+1.29}{0.57}{1.96} & \dci{+1.40}{0.72}{2.12} & \dci{+4.03}{3.27}{4.79} \\
\multicolumn{2}{@{}l}{Backbone: BiomedCLIP} & \dci{+3.30}{2.20}{4.33} & \dci{+1.32}{0.88}{1.73} & \dci{+0.95}{0.34}{1.53} & \dci{+0.32}{-0.32}{0.95} & \dci{+0.33}{-0.29}{0.95} & \dci{+0.74}{0.15}{1.33} \\
\multicolumn{2}{@{}l}{Backbone: XraySigLIP-B} & \dci{+3.96}{2.85}{5.01} & \dci{+0.82}{0.37}{1.25} & \dci{+0.76}{0.18}{1.33} & \dci{+0.94}{0.15}{1.70} & \dci{+1.44}{0.71}{2.18} & \dci{+2.60}{1.78}{3.35} \\
\bottomrule
\end{tabular}
\end{table*}
\FloatBarrier

\section{Swap Results Across All Metrics}
\label{sec:supp-swap-results}

\begin{figure*}[!htbp]
\centering
\includegraphics[width=\textwidth]{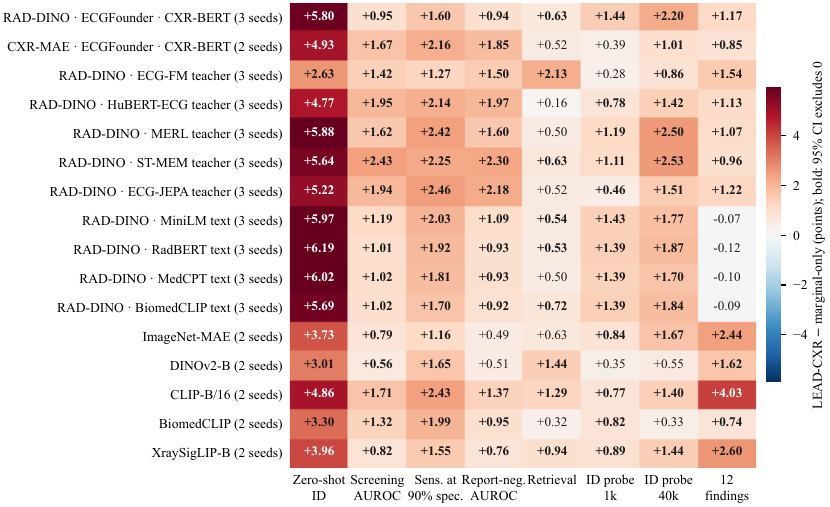}
\caption{\textbf{Objective Comparison Across Encoders.} Cells show \core minus marginal-only in points across backbones, ECG teachers, and report encoders. Bold values have $95\%$ CIs excluding zero.}
\label{fig:supp-robust}
\end{figure*}

\Cref{tab:supp-bb,fig:supp-robust} give the swap results. Identification improves
relative to marginal-only for every swap. The report encoder affects finding classification. Replacing CXR-BERT
with MiniLM changes identification by \dci{+0.17}{-0.38}{0.72} but lowers findings AUROC by
\dci{-1.24}{-1.53}{-0.95}. For all four text swaps, a findings advantage over marginal-only is not established.
On the five additional vision backbones, identification gains range from \dci{+3.01}{2.00}{4.10} on DINOv2-B
to \dci{+4.86}{3.77}{5.92} on CLIP-B/16. Findings gains over marginal-only remain positive on all five.
The stream lowers findings relative to \core w/o stream on DINOv2-B (\dci{-0.75}{-1.15}{-0.33})
and BiomedCLIP (\dci{-0.47}{-0.84}{-0.15}).

\FloatBarrier

\section{Laboratory-Panel Teacher}
\label{sec:supp-lab}
\label{sec:exp-general}

\paragraph{Setting.}
We replace ECGFounder with a routine laboratory panel on RAD-DINO.
The teacher uses the 20 laboratory measurements with the greatest coverage: blood-count measures, the basic
metabolic panel, magnesium, calcium and phosphate. Its 40-dimensional vector contains 20 winsorised,
standardised values and 20 presence indicators. We fit preprocessing statistics on non-development patients.
Snapshot panels use the nearest draw of each laboratory measurement within $\pm24$\,h of the image.
The stream contains same-patient laboratory events within $\pm30$\,d. Each event combines the teacher's laboratory
measurements recorded at that chart time. The snapshot takes the time offset of its closest present draw.
The time-conditioned prediction heads, stream sampling and matched negatives follow the ECG method.
Inference uses only the image.

\paragraph{Arms and evaluation.}
We compare frozen RAD-DINO, marginal-only, \core w/o stream, \core and shuffled \core,
using two training seeds per distilled arm. Shuffling moves the laboratory supervision bundles
across images while retaining the image and report losses.
The laboratory protocol and its endpoints were fixed before training. The snapshot pairing covers 272{,}402
non-development images and 26{,}819 development images. These are snapshot counts, not stream counts.
Of 32 laboratory measurements absent from the teacher, 27 meet the binary inclusion rule and form the
primary held-out endpoint. NT-proBNP and troponin T form the separate cardiac endpoint, averaged across both measurements.
Added information is the AUROC or $R^2$ gain over report, age, and sex; frozen has no zero-shot laboratory head.
Identification uses 4{,}273 development anchors and 16 matched candidates, with chance 6.25\%.
All laboratory evaluations use development patients and 2{,}000 shared patient-cluster bootstrap draws.

\begin{table*}[!htbp]
\centering
\caption{\textbf{Laboratory-Panel Distillation.} Laboratory scores are added AUROC or $R^2$ beyond report, age, and sex ($\times100$); identification is accuracy (\%). Brackets show $95\%$ patient-cluster CIs for scores and paired contrasts.}
\label{tab:supp-lab}
\small
\setlength{\tabcolsep}{3pt}
\begin{tabular}{@{}lcccc@{}}
\toprule
Encoder or contrast & Held-out flags (27) & Cardiac flags & Held-out $R^2$ (32) & Zero-shot ID \\
\midrule
Frozen & \vci{1.17}{0.78}{1.56} & \vci{0.12}{-1.73}{1.95} & \vci{2.77}{2.38}{3.17} & n/a \\
Marginal-only & \vci{1.83}{1.43}{2.25} & \vci{0.66}{-1.22}{2.38} & \vci{4.01}{3.56}{4.46} & \vci{16.73}{15.67}{17.78} \\
\core w/o stream & \vci{2.12}{1.70}{2.53} & \vci{0.85}{-1.07}{2.58} & \vci{4.50}{4.00}{4.97} & \vci{18.76}{17.64}{19.86} \\
\oursrow \core & \vci{2.22}{1.79}{2.65} & \vci{1.14}{-0.79}{2.90} & \vci{4.74}{4.22}{5.23} & \vci{18.96}{17.91}{20.00} \\
\core, shuffled & \vci{1.50}{1.11}{1.89} & \vci{0.59}{-1.20}{2.20} & \vci{3.35}{2.92}{3.75} & \vci{5.32}{4.82}{5.85} \\
\midrule
\multicolumn{5}{@{}l}{\emph{Paired contrasts}} \\
\core $-$ frozen & \dci{+1.05}{0.85}{1.25} & \dci{+1.03}{-0.04}{2.24} & \dci{+1.97}{1.73}{2.21} & n/a \\
\core $-$ marginal-only & \dci{+0.38}{0.25}{0.52} & \dci{+0.49}{-0.27}{1.40} & \dci{+0.73}{0.58}{0.87} & \dci{+2.22}{1.16}{3.33} \\
\core $-$ \core w/o stream & \dci{+0.10}{0.03}{0.18} & \dci{+0.29}{-0.05}{0.66} & \dci{+0.25}{0.18}{0.31} & \dci{+0.20}{-0.37}{0.80} \\
\core $-$ shuffled & \dci{+0.72}{0.55}{0.88} & \dci{+0.55}{-0.19}{1.43} & \dci{+1.40}{1.21}{1.58} & \dci{+13.63}{12.45}{14.77} \\
Shuffled $-$ frozen & \dci{+0.33}{0.21}{0.46} & \dci{+0.48}{-0.23}{1.15} & \dci{+0.57}{0.47}{0.68} & n/a \\
\bottomrule
\end{tabular}
\end{table*}

\paragraph{Results and controls.}
\core improves held-out laboratory flags over frozen, marginal-only, and snapshot features (\cref{tab:supp-lab}).
The stream's identification interval includes zero.
Shuffled supervision yields near-chance identification but retains gains over frozen features, so the total gain cannot be attributed entirely to image and laboratory pairing.
All combined cardiac-endpoint contrasts include zero; these results support laboratory supervision on held-out measurements without establishing a cardiac-endpoint gain.
\FloatBarrier

\section{Distance from the Training Distribution}
\label{sec:supp-shift}

This section supports \cref{sec:exp-shift}. Each external test image is placed by its Mahalanobis distance in Inception features from $25{,}000$ MIMIC-CXR training images.
Sliding windows hold $10\%$ of images; the farthest-$10\%$ comparison uses the tail of images least similar to MIMIC-CXR.
Intervals are $95\%$ bootstrap CIs over patients (NIH-14, CheXchoNet) or images (VinDr-CXR), $1{,}000$ draws, with trained runs held fixed.
\Cref{tab:supp-shift-main} reports the gains on the two main encoders over all images, on the farthest $10\%$, and as a slope across distance.

\begin{table}[!htbp]
\centering
\caption{\textbf{Gains by distance on the two main encoders.} AUROC points, five matched seeds. Slope: change in gain per $10$ distance units across the ten tenths of distance.}
\label{tab:supp-shift-main}
\footnotesize
\setlength{\tabcolsep}{3pt}
\begin{tabular}{@{}lllccc@{}}
\toprule
Dataset & Encoder & Gain of \core over & All images & Farthest $10\%$ & Slope \\
\midrule
NIH-14 & RAD-DINO & frozen & \dci{+2.26}{2.02}{2.53} & \dci{+1.77}{1.06}{2.45} & \dci{-0.11}{-0.37}{0.15} \\
 & & marginal-only & \dci{+1.07}{0.93}{1.22} & \dci{+0.89}{0.48}{1.28} & \dci{-0.06}{-0.22}{0.10} \\
 & CXR-MAE & frozen & \dci{+1.97}{1.68}{2.24} & \dci{+1.80}{1.15}{2.50} & \dci{-0.20}{-0.45}{0.06} \\
 & & marginal-only & \dci{+1.11}{0.98}{1.24} & \dci{+1.03}{0.63}{1.40} & \dci{-0.07}{-0.23}{0.09} \\
\midrule
VinDr-CXR & RAD-DINO & frozen & \dci{+1.34}{0.97}{1.76} & \dci{+1.88}{0.58}{3.56} & \dci{+0.08}{-0.65}{0.82} \\
 & & marginal-only & \dci{+0.73}{0.50}{0.97} & \dci{+0.87}{0.12}{1.81} & \dci{-0.18}{-0.67}{0.29} \\
 & CXR-MAE & frozen & \dci{+3.97}{3.36}{4.59} & \dci{+2.88}{1.30}{4.54} & \dci{-0.37}{-1.46}{0.72} \\
 & & marginal-only & \dci{+1.80}{1.43}{2.19} & \dci{+0.84}{-0.29}{1.95} & \dci{-0.06}{-0.77}{0.61} \\
\midrule
CheXchoNet & RAD-DINO & frozen & \dci{+1.17}{0.64}{1.71} & \dci{+0.62}{-0.79}{2.09} & \dci{-0.20}{-0.71}{0.30} \\
 & & marginal-only & \dci{+0.34}{0.01}{0.66} & \dci{-0.05}{-0.91}{0.92} & \dci{-0.16}{-0.44}{0.15} \\
 & CXR-MAE & frozen & \dci{+0.87}{0.32}{1.42} & \dci{+0.03}{-1.37}{1.54} & \dci{-0.53}{-1.03}{-0.02} \\
 & & marginal-only & \dci{+0.10}{-0.19}{0.37} & \dci{+0.32}{-0.50}{1.18} & \dci{-0.01}{-0.29}{0.25} \\
\bottomrule
\end{tabular}
\end{table}

\begin{figure*}[!htbp]
\centering
\includegraphics[width=\textwidth]{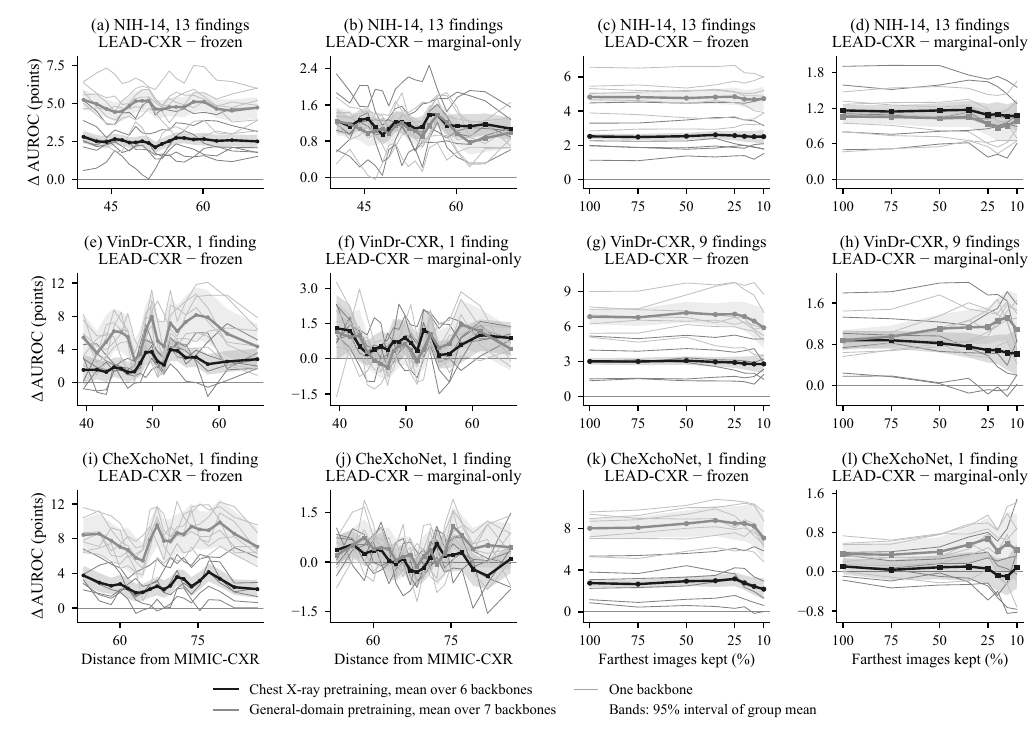}
\caption{\textbf{Gains by distance on 13 backbones.} Thin lines are single backbones; thick lines are means over chest X-ray and general-domain backbones. Rows: NIH-14, VinDr-CXR, CheXchoNet.}
\label{fig:supp-shift-backbones}
\end{figure*}

\paragraph{Thirteen backbones.}
Pooled over the $13$ backbones, the gain over frozen features in the farthest $10\%$ is \dci{+3.70}{3.19}{4.17} on NIH-14, \dci{+4.45}{3.40}{5.55} on VinDr-CXR and \dci{+4.81}{3.43}{6.21} on CheXchoNet, and the gain over marginal-only is \dci{+1.03}{0.78}{1.28}, \dci{+0.87}{0.44}{1.35} and \dci{+0.28}{-0.15}{0.75} (\cref{fig:supp-shift-backbones}).
The gain over frozen features is two to three times larger on general-domain than on chest X-ray backbones; the gain over marginal-only is similar in both groups.
No pooled slope excludes zero on any dataset, and per-backbone slopes that exclude zero are mixed in sign, as expected by chance across $78$ cells.

\begin{table}[!htbp]
\centering
\caption{\textbf{The stream does not add to external transfer.} \core minus \core w/o stream, AUROC points.}
\label{tab:supp-shift-stream}
\footnotesize
\setlength{\tabcolsep}{2.5pt}
\begin{tabular}{@{}lcccc@{}}
\toprule
& \multicolumn{2}{c}{RAD-DINO} & \multicolumn{2}{c}{13 backbones} \\
\cmidrule(lr){2-3}\cmidrule(l){4-5}
Dataset & All & Farthest $10\%$ & All & Farthest $10\%$ \\
\midrule
NIH-14 & \dci{+0.01}{-0.05}{0.07} & \dci{+0.03}{-0.14}{0.20} & \dci{-0.20}{-0.24}{-0.17} & \dci{-0.22}{-0.32}{-0.12} \\
VinDr-CXR & \dci{+0.11}{0.01}{0.19} & \dci{+0.18}{-0.11}{0.49} & \dci{-0.34}{-0.42}{-0.27} & \dci{-0.29}{-0.52}{-0.02} \\
CheXchoNet & \dci{+0.09}{-0.05}{0.23} & \dci{+0.11}{-0.25}{0.51} & \dci{+0.07}{-0.01}{0.15} & \dci{+0.03}{-0.22}{0.28} \\
\bottomrule
\end{tabular}
\end{table}

\paragraph{The stream and external transfer.}
On these external datasets \core is not better than \core w/o stream (\cref{tab:supp-shift-stream}). On CXR-MAE it is slightly worse on NIH-14 (\dci{-0.13}{-0.19}{-0.07}) and VinDr-CXR (\dci{-0.36}{-0.46}{-0.25}), with all five seeds below zero. The far-tail gains over frozen features and over marginal-only are therefore shared with \core w/o stream.

\begin{figure*}[!htbp]
\centering
\includegraphics[width=\textwidth]{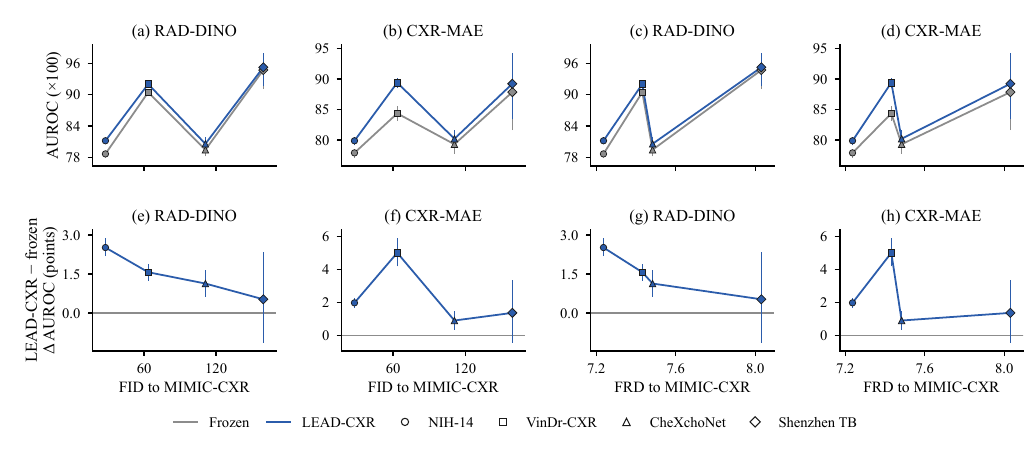}
\caption{\textbf{Dataset-level distance.} Frozen and \core AUROC (top) and their difference (bottom) against FID and FRD from MIMIC-CXR, on NIH-14, VinDr-CXR, CheXchoNet and Shenzhen TB.}
\label{fig:supp-shift-fid}
\end{figure*}

\paragraph{Dataset-level distance.}
By FID~\cite{heusel2017gans}, the external sets lie at $27.8$ (NIH-14), $63.5$ (VinDr-CXR), $111.1$ (CheXchoNet) and $159.3$ (Shenzhen TB), against $2.6$ for held-out MIMIC-CXR images (\cref{fig:supp-shift-fid}). FRD separates only Shenzhen TB from the other three, whose order changes with the reference size.
With four datasets that also differ in task, the AUROC level follows the dataset rather than its distance, and no trend is claimed.
\FloatBarrier

\section*{H. Validation and Scope}

\section{Official ECG Validation}
\label{sec:exp-val}

After freezing the development results, we scored the official validation split under the pre-registered protocol.
We scored it once for \core w/o stream and once for \core.
The split contains 981 images and 347 report-matched anchors, so its intervals are wide. The pre-registered primary contrast is report-matched zero-shot identification, \core
minus marginal-only, on each backbone. On CXR-MAE, \core improves identification by \dci{+4.47}{0.28}{8.79}, supporting
the primary claim on this backbone. On RAD-DINO the gain is \dci{+1.54}{-1.92}{5.19}; its interval includes
zero, so the claim is not confirmed there. On the five additional backbones, the point estimates range from
$-0.86$ to $+1.73$. For reference, \core w/o stream gave \dci{+0.67}{-2.88}{4.23} on RAD-DINO and
\dci{+1.30}{-2.88}{5.33} on CXR-MAE in its own validation run. The two runs are not paired, so this split does
not directly test the stream contribution. On RAD-DINO the validation estimate is below the development gain of
\dci{+5.80}{4.74}{6.83} (\cref{sec:exp-ablation}).
\FloatBarrier

\section{Scope of Additional Analyses}
\label{sec:supp-pending}

The official ECG validation is complete (\cref{sec:exp-val}); the time-conditioned design was chosen on development data, and the test split has never been read.
\FloatBarrier

\section*{I. Interpretability}

\section{Spatial Evidence and Occlusion}
\label{sec:supp-spatial}

The occlusion and attribution maps use the zero-shot conditional head, with the first seed for maps; candidate ECGs remain fixed.

\paragraph{Occlusion relative to frozen.}
We use an identification probe on $z$ for both frozen and distilled encoders, since frozen encoders
have no ECG head. On the 3{,}482 anchors with usable heart masks, heart occlusion lowers \core's
accuracy more than frozen by \dci{+4.07}{2.92}{5.30} points on RAD-DINO and
\dci{+2.16}{0.96}{3.34} on CXR-MAE. The additional heart-over-lung drop relative to frozen is
\dci{+1.92}{0.70}{3.08} and \dci{+1.80}{0.66}{2.95}, respectively.
This comparison supports greater reliance on the cardiac region for the probe readout.

\begin{figure*}[!htbp]
\centering
\includegraphics[width=\textwidth]{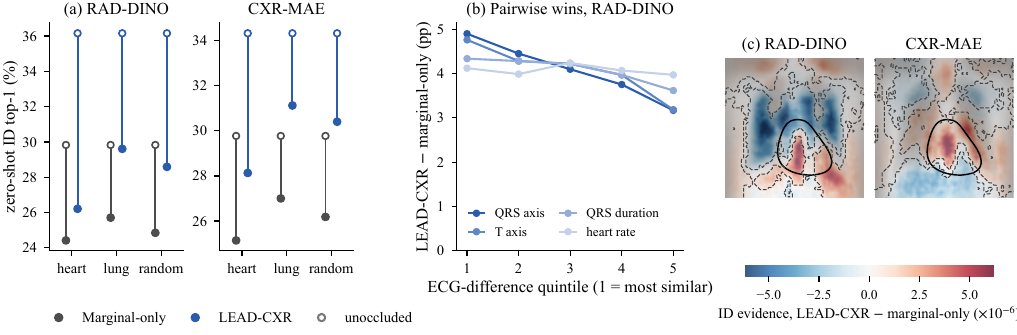}
\caption{\textbf{Identification and Attribution.} Panels compare zero-shot identification under occlusion, pairwise wins by ECG difference, and integrated-gradients evidence for \core minus marginal-only. Open and filled markers denote unoccluded and occluded scores; dashed contours enclose cells whose $95\%$ CI includes zero.}
\label{fig:supp-occlusion}
\end{figure*}

\paragraph{Zero-shot identification.}
The ECG-head occlusion analysis in \cref{fig:supp-occlusion} compares \core with marginal-only.
On RAD-DINO, \core's top-1 accuracy changes from 36.16\% unoccluded to 26.21\% with the heart
occluded. Accuracy is 29.61\% with an equal-area lung patch and 28.59\% with a random patch.
Its advantage over marginal-only falls from 6.33 to 1.79 points under heart occlusion.
The excess heart-over-lung loss of this lead is \dci{+2.11}{0.84}{3.35} on RAD-DINO and
\dci{+1.13}{-0.22}{2.37} on CXR-MAE. The latter interval includes zero.

\FloatBarrier

\section{Region-Pooled Information}
\label{sec:supp-regions}

\paragraph{Region-pooled information.}
Probes on heart-region tokens show added information beyond report, age and sex of 3.94 points
on RAD-DINO and 4.03 on CXR-MAE. Their gains over frozen features from the same regions are
\dci{+0.43}{0.22}{0.63} and \dci{+0.48}{0.33}{0.64}. The corresponding [CLS] values are
4.22 and 4.21, so the heart tokens retain 93\% and 96\% of the [CLS] information.
The gain is not confined to the heart. For RAD-DINO, right- and left-lung tokens improve over
marginal-only by \dci{+0.17}{0.05}{0.30} and \dci{+0.13}{0.02}{0.24}.
The anatomy-aligned $12\times12$ analysis gives heart localisation indices of
\vci{0.158}{0.147}{0.168} and \vci{0.141}{0.129}{0.151}.
The changes from frozen are \dci{-0.008}{-0.014}{-0.003} and
\dci{-0.012}{-0.015}{-0.008}. These indices are unitless, not percentage points.
An increase in total information therefore need not imply a larger share in the heart region.
\FloatBarrier

\section{Attention and Attribution Limits}
\label{sec:supp-attention}

\begin{figure*}[!htbp]
\centering
\includegraphics[width=\textwidth]{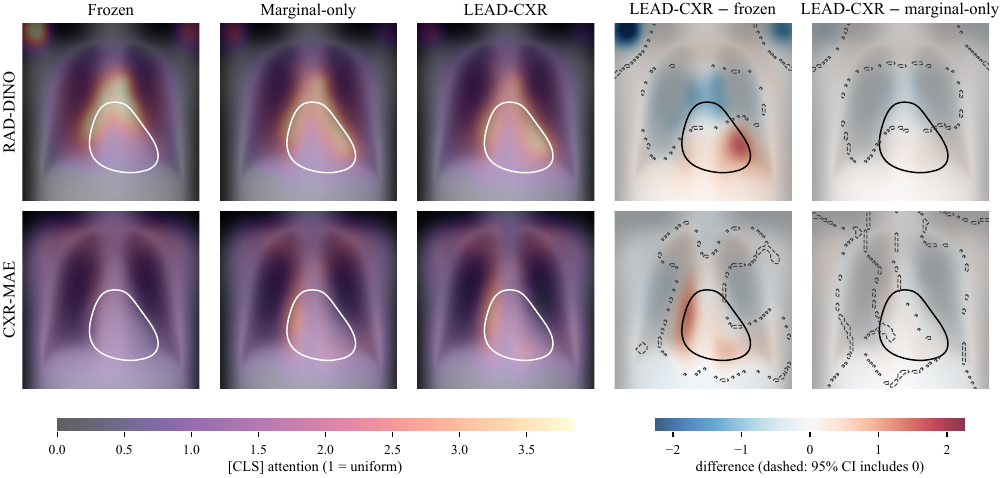}
\caption{\textbf{Last-Layer Attention.} Columns compare frozen, marginal-only, and \core encoders and their differences in a normalised thorax frame ($1$ is uniform). Dashed contours enclose cells whose $95\%$ CI includes zero.}
\label{fig:supp-lastlayer}
\end{figure*}

\begin{figure}[!htbp]
\setlength{\columnwidth}{\suppcolumnwidth}
\centering
\includegraphics[width=0.5\columnwidth]{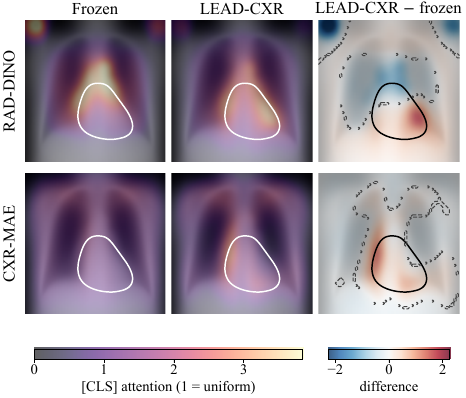}
\caption{\textbf{Attention Before and After \core.} Rows compare RAD-DINO and CXR-MAE; columns show frozen, \core, and their difference. Mean last-layer [CLS] attention is normalised so that one is uniform.}
\label{fig:attention}
\end{figure}

\paragraph{Attention.}
We chose the last-layer readout after examining an exploratory subset. We then assessed it on 7{,}099 other
development images. Heart enrichment rises over frozen by \dci{+0.42}{0.40}{0.43} on RAD-DINO
and \dci{+0.47}{0.46}{0.48} on CXR-MAE (\cref{fig:supp-lastlayer,fig:attention}).
The smaller differences from marginal-only are \dci{+0.05}{0.04}{0.05} and
\dci{+0.03}{0.03}{0.04}. Attention and attribution describe the readout; they do not by
themselves identify the physiological feature used.

The branch analysis in \cref{sec:supp-trait} does not establish a biological separation of trait and state inside the heads.
\FloatBarrier

\end{document}